\documentclass[10pt,twocolumn,letterpaper]{article}

\usepackage[pagenumbers]{cvpr} 

\usepackage{listings}
\usepackage[most]{tcolorbox}
\definecolor{lstbg}{HTML}{F6F5F1}
\definecolor{lstrule}{HTML}{6B5A50}
\definecolor{lstvar}{HTML}{3B7CA8}
\definecolor{lstkw}{HTML}{8A3B2E}
\definecolor{lststr}{HTML}{2E7D5B}
\definecolor{lstcom}{HTML}{8C8C8C}
\newcommand{\lstfont}{\fontfamily{lmtt}\fontsize{6.6}{7.9}\selectfont}
\tcbset{lstframe/.style={enhanced,breakable,colback=lstbg,frame hidden,boxrule=0pt,sharp corners,borderline west={2pt}{0pt}{lstrule},left=6pt,right=5pt,top=6pt,bottom=3pt,before skip=7pt,after skip=7pt,attach boxed title to top left={xshift=4pt,yshift=-5pt},boxed title style={colback=lstrule,frame hidden,sharp corners,boxrule=0pt,left=3pt,right=3pt,top=1pt,bottom=1pt},coltitle=white,fonttitle=\bfseries\footnotesize}}
\newtcolorbox{promptbox}[1]{lstframe,title={#1},fontupper=\lstfont\raggedright,before upper={\setlength{\parskip}{2pt}\setlength{\parindent}{0pt}\frenchspacing\def\{{\char123}\def\}{\char125}\def\_{\char95}}}
\lstdefinestyle{codestyle}{basicstyle=\lstfont,aboveskip=0pt,belowskip=0pt,breaklines=true,breakindent=1.5em,columns=fullflexible,keepspaces=true,showstringspaces=false,language=Python,keywordstyle=\color{lstkw},stringstyle=\color{lststr},commentstyle=\color{lstcom}\itshape,morekeywords={True,False,None}}
\newtcblisting{codebox}[1]{lstframe,title={#1},listing only,listing options={style=codestyle}}
\newlist{plist}{itemize}{2}
\setlist[plist]{label=-,leftmargin=1.2em,labelsep=0.5em,itemsep=0pt,parsep=0pt,topsep=0pt,partopsep=0pt}
\newlist{pnum}{enumerate}{1}
\setlist[pnum]{label=\arabic*.,leftmargin=1.6em,labelsep=0.5em,itemsep=0pt,parsep=0pt,topsep=0pt,partopsep=0pt}
\newcommand{\ph}[1]{\textcolor{lstvar}{\{#1\}}}
\newcommand{\psec}[1]{\#\# #1\par}
\providecommand{\linenumbers}{}
\providecommand{\nolinenumbers}{}
\BeforeBeginEnvironment{promptbox}{\par\nolinenumbers}
\AfterEndEnvironment{promptbox}{\par\linenumbers}
\BeforeBeginEnvironment{codebox}{\par\nolinenumbers}
\AfterEndEnvironment{codebox}{\par\linenumbers}

\definecolor{cvprblue}{rgb}{0.21,0.49,0.74}
\usepackage[pagebackref,breaklinks,colorlinks,allcolors=cvprblue]{hyperref}

\def\confName{CVPR}
\def\confYear{2027}

\makeatletter
\newcommand{\printfnsymbol}[1]{%
    \textsuperscript{\@fnsymbol{#1}}%
}
\makeatother

\title{Building New York City with Agents}

\author{
Zizhang Li\textsuperscript{1,2}\printfnsymbol{1} \; 
Carlos Esteves\textsuperscript{2} \;
Haochen Wang\textsuperscript{3} \;
\\
Aleksander Hołyński\textsuperscript{3} \;
Noah Snavely\textsuperscript{3} \;
Jiajun Wu\textsuperscript{1} \;
Ameesh Makadia\textsuperscript{2} \;
\\[0.5em]
\textsuperscript{1}Stanford University \quad
\textsuperscript{2}Google Research \quad
\textsuperscript{3}Google DeepMind
\\
\\
{\normalsize\url{https://kyleleey.github.io/city_agent_web}}
}

\begin{document}
\newcommand{\ba}{\boldsymbol{a}}\newcommand{\bA}{\boldsymbol{A}}
\newcommand{\bb}{\boldsymbol{b}}\newcommand{\bB}{\boldsymbol{B}}
\newcommand{\bc}{\boldsymbol{c}}\newcommand{\bC}{\boldsymbol{C}}
\newcommand{\bd}{\boldsymbol{d}}\newcommand{\bD}{\boldsymbol{D}}
\newcommand{\be}{\boldsymbol{e}}\newcommand{\bE}{\boldsymbol{E}}
\newcommand{\bff}{\boldsymbol{f}}\newcommand{\bF}{\boldsymbol{F}} %
\newcommand{\bg}{\boldsymbol{g}}\newcommand{\bG}{\boldsymbol{G}}
\newcommand{\bh}{\boldsymbol{h}}\newcommand{\bH}{\boldsymbol{H}}
\newcommand{\bi}{\boldsymbol{i}}\newcommand{\bI}{\boldsymbol{I}}
\newcommand{\bj}{\boldsymbol{j}}\newcommand{\bJ}{\boldsymbol{J}}
\newcommand{\bk}{\boldsymbol{k}}\newcommand{\bK}{\boldsymbol{K}}
\newcommand{\bl}{\boldsymbol{l}}\newcommand{\bL}{\boldsymbol{L}}
\newcommand{\bm}{\boldsymbol{m}}\newcommand{\bM}{\boldsymbol{M}}
\newcommand{\bn}{\boldsymbol{n}}\newcommand{\bN}{\boldsymbol{N}}
\newcommand{\bo}{\boldsymbol{o}}\newcommand{\bO}{\boldsymbol{O}}
\newcommand{\bp}{\boldsymbol{p}}\newcommand{\bP}{\boldsymbol{P}}
\newcommand{\bq}{\boldsymbol{q}}\newcommand{\bQ}{\boldsymbol{Q}}
\newcommand{\br}{\boldsymbol{r}}\newcommand{\bR}{\boldsymbol{R}}
\newcommand{\bs}{\boldsymbol{s}}\newcommand{\bS}{\boldsymbol{S}}
\newcommand{\bt}{\boldsymbol{t}}\newcommand{\bT}{\boldsymbol{T}}
\newcommand{\bu}{\boldsymbol{u}}\newcommand{\bU}{\boldsymbol{U}}
\newcommand{\bv}{\boldsymbol{v}}\newcommand{\bV}{\boldsymbol{V}}
\newcommand{\bw}{\boldsymbol{w}}\newcommand{\bW}{\boldsymbol{W}}
\newcommand{\bx}{\boldsymbol{x}}\newcommand{\bX}{\boldsymbol{X}}
\newcommand{\by}{\boldsymbol{y}}\newcommand{\bY}{\boldsymbol{Y}}
\newcommand{\bz}{\boldsymbol{z}}\newcommand{\bZ}{\boldsymbol{Z}}

\newcommand{\balpha}{\boldsymbol{\alpha}}\newcommand{\bAlpha}{\boldsymbol{\Alpha}}
\newcommand{\bbeta}{\boldsymbol{\beta}}\newcommand{\bBeta}{\boldsymbol{\Beta}}
\newcommand{\bgamma}{\boldsymbol{\gamma}}\newcommand{\bGamma}{\boldsymbol{\Gamma}}
\newcommand{\bdelta}{\boldsymbol{\delta}}\newcommand{\bDelta}{\boldsymbol{\Delta}}
\newcommand{\bepsilon}{\boldsymbol{\epsilon}}\newcommand{\bEpsilon}{\boldsymbol{\Epsilon}}
\newcommand{\bzeta}{\boldsymbol{\zeta}}\newcommand{\bZeta}{\boldsymbol{\Zeta}}
\newcommand{\beeta}{\boldsymbol{\eta}}\newcommand{\bEta}{\boldsymbol{\Eta}} %
\newcommand{\btheta}{\boldsymbol{\theta}}\newcommand{\bTheta}{\boldsymbol{\Theta}}
\newcommand{\biota}{\boldsymbol{\iota}}\newcommand{\bIota}{\boldsymbol{\Iota}}
\newcommand{\bkappa}{\boldsymbol{\kappa}}\newcommand{\bKappa}{\boldsymbol{\Kappa}}
\newcommand{\blambda}{\boldsymbol{\lambda}}\newcommand{\bLambda}{\boldsymbol{\Lambda}}
\newcommand{\bmu}{\boldsymbol{\mu}}\newcommand{\bMu}{\boldsymbol{\Mu}}
\newcommand{\bnu}{\boldsymbol{\nu}}\newcommand{\bNu}{\boldsymbol{\Nu}}
\newcommand{\bxi}{\boldsymbol{\xi}}\newcommand{\bXi}{\boldsymbol{\Xi}}
\newcommand{\bomikron}{\boldsymbol{\omikron}}\newcommand{\bOmikron}{\boldsymbol{\Omikron}}
\newcommand{\bpi}{\boldsymbol{\pi}}\newcommand{\bPi}{\boldsymbol{\Pi}}
\newcommand{\brho}{\boldsymbol{\rho}}\newcommand{\bRho}{\boldsymbol{\Rho}}
\newcommand{\bsigma}{\boldsymbol{\sigma}}\newcommand{\bSigma}{\boldsymbol{\Sigma}}
\newcommand{\btau}{\boldsymbol{\tau}}\newcommand{\bTau}{\boldsymbol{\Tau}}
\newcommand{\bypsilon}{\boldsymbol{\ypsilon}}\newcommand{\bYpsilon}{\boldsymbol{\Ypsilon}}
\newcommand{\bphi}{\boldsymbol{\phi}}\newcommand{\bPhi}{\boldsymbol{\Phi}}
\newcommand{\bchi}{\boldsymbol{\chi}}\newcommand{\bChi}{\boldsymbol{\Chi}}
\newcommand{\bpsi}{\boldsymbol{\psi}}\newcommand{\bPsi}{\boldsymbol{\Psi}}
\newcommand{\bomega}{\boldsymbol{\omega}}\newcommand{\bOmega}{\boldsymbol{\Omega}}

\newcommand{\nA}{\mathbb{A}}
\newcommand{\nB}{\mathbb{B}}
\newcommand{\nC}{\mathbb{C}}
\newcommand{\nD}{\mathbb{D}}
\newcommand{\nE}{\mathbb{E}}
\newcommand{\nF}{\mathbb{F}}
\newcommand{\nG}{\mathbb{G}}
\newcommand{\nH}{\mathbb{H}}
\newcommand{\nI}{\mathbb{I}}
\newcommand{\nJ}{\mathbb{J}}
\newcommand{\nK}{\mathbb{K}}
\newcommand{\nL}{\mathbb{L}}
\newcommand{\nM}{\mathbb{M}}
\newcommand{\nN}{\mathbb{N}}
\newcommand{\nO}{\mathbb{O}}
\newcommand{\nP}{\mathbb{P}}
\newcommand{\nQ}{\mathbb{Q}}
\newcommand{\nR}{\mathbb{R}}
\newcommand{\nS}{\mathbb{S}}
\newcommand{\nT}{\mathbb{T}}
\newcommand{\nU}{\mathbb{U}}
\newcommand{\nV}{\mathbb{V}}
\newcommand{\nW}{\mathbb{W}}
\newcommand{\nX}{\mathbb{X}}
\newcommand{\nY}{\mathbb{Y}}
\newcommand{\nZ}{\mathbb{Z}}

\newcommand{\cA}{\mathcal{A}}
\newcommand{\cB}{\mathcal{B}}
\newcommand{\cC}{\mathcal{C}}
\newcommand{\cD}{\mathcal{D}}
\newcommand{\cE}{\mathcal{E}}
\newcommand{\cF}{\mathcal{F}}
\newcommand{\cG}{\mathcal{G}}
\newcommand{\cH}{\mathcal{H}}
\newcommand{\cI}{\mathcal{I}}
\newcommand{\cJ}{\mathcal{J}}
\newcommand{\cK}{\mathcal{K}}
\newcommand{\cL}{\mathcal{L}}
\newcommand{\cM}{\mathcal{M}}
\newcommand{\cN}{\mathcal{N}}
\newcommand{\cO}{\mathcal{O}}
\newcommand{\cP}{\mathcal{P}}
\newcommand{\cQ}{\mathcal{Q}}
\newcommand{\cR}{\mathcal{R}}
\newcommand{\cS}{\mathcal{S}}
\newcommand{\cT}{\mathcal{T}}
\newcommand{\cU}{\mathcal{U}}
\newcommand{\cV}{\mathcal{V}}
\newcommand{\cW}{\mathcal{W}}
\newcommand{\cX}{\mathcal{X}}
\newcommand{\cY}{\mathcal{Y}}
\newcommand{\cZ}{\mathcal{Z}}

\newcommand{\figref}[1]{Fig.~\ref{#1}}
\newcommand{\secref}[1]{Section~\ref{#1}}
\newcommand{\algref}[1]{Algorithm~\ref{#1}}
\newcommand{\eqnref}[1]{Eq.~\eqref{#1}}
\newcommand{\tabref}[1]{Table~\ref{#1}}

\def\mc{\mathcal}
\def\mb{\boldsymbol}

\newcommand{\T}{^{\raisemath{-1pt}{\mathsf{T}}}}

\newcommand{\Perp}{\perp\!\!\! \perp}

\makeatletter
\DeclareRobustCommand\onedot{\futurelet\@let@token\@onedot}
\def\@onedot{\ifx\@let@token.\else.\null\fi\xspace}
\def\eg{e.g\onedot,\xspace} \def\Eg{E.g\onedot,\xspace}
\def\ie{i.e\onedot,\xspace} \def\Ie{I.e\onedot,\xspace}
\def\cf{cf\onedot} \def\Cf{Cf\onedot}
\def\etc{etc\onedot}
\def\vs{vs\onedot}
\def\wrt{wrt\onedot}
\def\dof{d.o.f\onedot}
\def\etal{et~al\onedot}
\def\iid{i.i.d\onedot}
\def\evs{\emph{vs}\onedot}
\makeatother

\newcommand*\rot{\rotatebox{90}}

\newcommand{\boldparagraph}[1]{\vspace{0.4em}\noindent{\bf #1:}}

\definecolor{darkgreen}{rgb}{0,0.7,0}
\definecolor{lightred}{rgb}{1.,0.5,0.5}

\crefname{section}{Sec.}{Secs.}
\Crefname{section}{Section}{Sections}
\Crefname{table}{Table}{Tables}
\crefname{table}{Tab.}{Tabs.}

\twocolumn[\maketitle\begin{center}
    \includegraphics[trim={0px 0px 0px 0px}, clip, width=\linewidth]{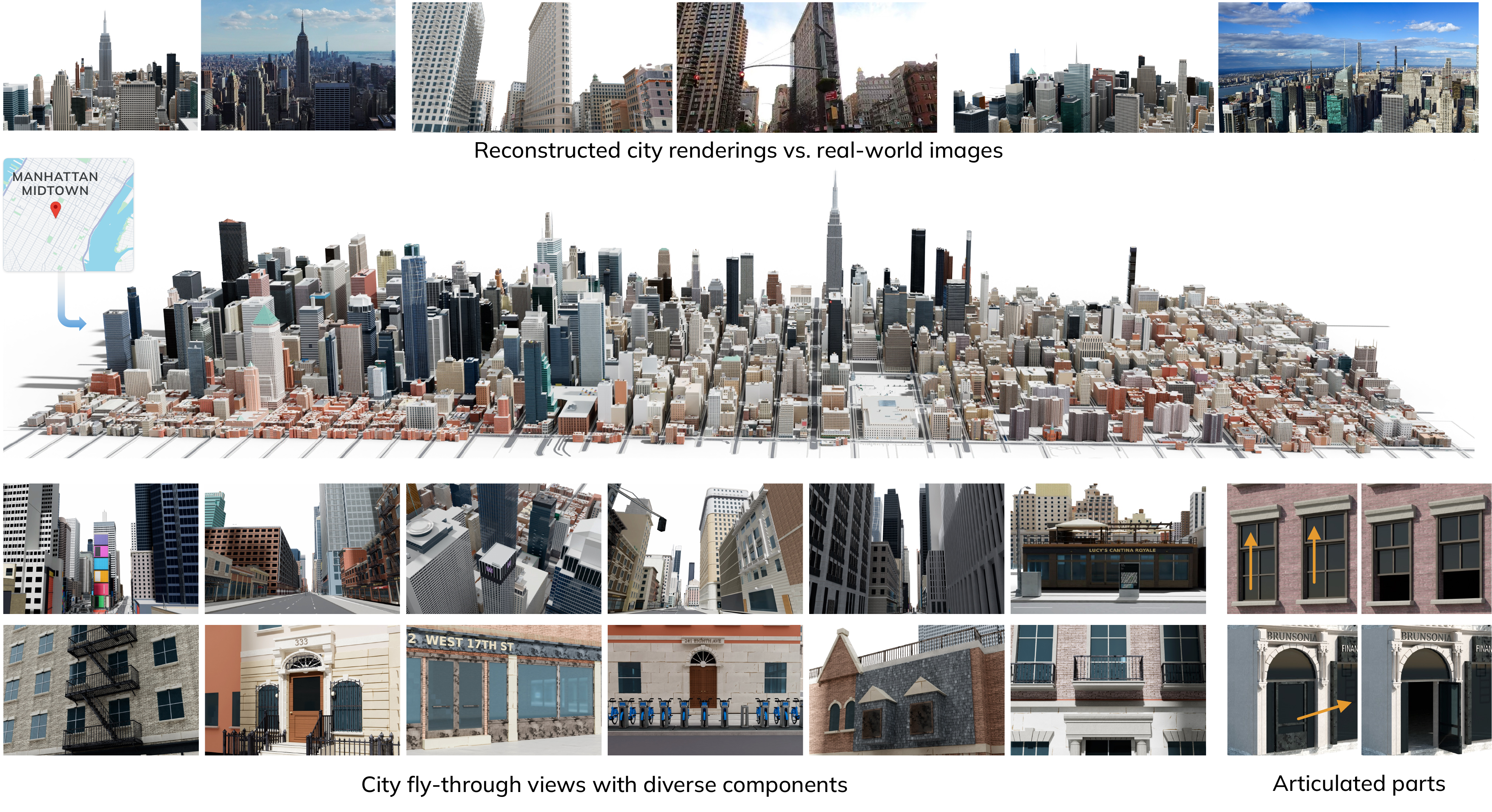}
\end{center}
\vspace{-0.5cm}
\captionof{figure}{\textbf{Reconstructing a real-world city.} Starting from building map locations, our agentic framework reconstructs a whole district of Midtown Manhattan in New York City as executable programs. The top row compares our renderings with real photos from the same viewpoints, and the bottom two rows show diverse architectural components and the articulated windows and doors of our buildings.}
\label{fig:teaser}\bigbreak]

\def\thefootnote{*}\footnotetext[1]{Work completed during an internship at Google Research}\def\thefootnote{\arabic{footnote}}

\begin{abstract}

We present an agentic framework for reconstructing real-world cities as articulated 3D digital twins with 
semantic parts, operable joints, carved openings and interior floors, starting from building map locations. While prior works are restricted to static surface shells or generic procedural layouts, we equip coding agents with a structured domain harness to synthesize faithful, executable 3D building programs. The harness first retrieves and grounds multi-modal data from maps, street and aerial imagery, and web facts into a specification fixing each building's coarse structure. Conditioned on this specification, the agent iteratively programs the facades, architectural elements and shapes using a hierarchical building SDK, refining with geometric and visual verifier checks. Furthermore, because scaling frontier agents across thousands of buildings is prohibitively expensive, we introduce \emph{harness evolving}, which distills and merges recurring 3D structures from a small set of strong runs into tested skill functions to transfer frontier capabilities to a low-cost agent. Experimental results across thousands of city buildings demonstrate that our approach outperforms bare coding agents while scaling near-frontier accuracy and diversity across an entire urban district at a fraction of the cost.

\vspace{-0.4em}


\end{abstract}
\section{Introduction}
\label{sec:intro}

Reconstructing real-world cities as functional 3D digital twins is a foundational problem for urban simulation~\cite{ju2026urbanground,shan2021research}, virtual reality~\cite{vincur2017vr,tan2016evolution}, and embodied AI research~\cite{savva2019habitat,zhao2025resilient}. Specifically, a reconstructed city is far more useful when its buildings 
go beyond a single fused surface to include semantic parts, operable doors and windows mounted on physical joints~\cite{chen2024urdformer,zhao2025real2code}, and interior floors. Reconstructing such articulated, programmable 3D assets directly for real-world cities bridges the gap between static visual mapping and interactive simulation.

However, existing paradigms struggle to produce these desired reconstructions of real-world buildings at city scale. 
Image and sensor-based reconstruction methods, like structure-from-motion~\cite{agarwal2011building,schonberger2016structure}, neural radiance fields~\cite{mildenhall2021nerf,tancik2022block,rematas2022urban}, and 3D generative models~\cite{xie2024citydreamer}, are designed to accurately capture geometry and appearance, yet they output unsegmented representations without semantic parts or joints, and degrade under occlusions or noisy poses.  
On the other hand, procedural modeling approaches for structured 3D buildings and city layouts~\cite{parish2001procedural,muller2006procedural,raistrick2023infinite,osm2world} yield clean geometry by design, but lack the expressivity to reflect the complexity and irregularity of real-world urban scenarios.

LLM-based coding agents~\cite{Anthropic2026Claude,OpenAI2026Codex} have emerged as a promising alternative for 3D modeling and reconstruction~\cite{2026blendermcp,2026img2threejs,zhou2026articraft}, representing 3D geometry as executable code with clean part hierarchies and articulated joints.
Yet most agentic methods generate plausible scenes from text~\cite{yang2024holodeck,sun20253d} or model objects and indoor rooms from clean, well-specified inputs~\cite{zhou2026articraft,huang2026litereality}, whereas a real building must be inferred from partial, conflicting public data. We find that even a frontier coding agent, given a building's address, web access and a large budget, misjudges its shape and can reduce diverse parts to generic boxes.

While modern coding agents can already generate 3D building programs, unlocking their full potential on real-world architecture requires wrapping the agent in an appropriate domain harness~\cite{yang2024swe} tailored to this task. Given only the map locations of buildings in a city, we design a structured harness that reconstructs each building as a Python program compiled into articulated unified robot description format~(URDF) file and meshes through two core components. First, because no single data source suffices from a map location alone, our harness automatically retrieves and grounds useful multi-modal data, including map footprints and tags, posed street-level views, aerial imagery, and web facts, guiding the agent to compile them into a unified specification that fixes the building's site, overall massing, and storey layout before modeling begins. Next, rather than generating raw meshes in a single pass, the builder agent writes code for the remaining facade organization, architectural elements, and articulated parts using a hierarchical building \textit{Software Development Kit}~(SDK) paired with closed-loop verifying checks, ensuring that coarse massing is locked, joints are physically valid, and renderings of the building align with the retrieved photos.

Within this harness, reconstruction quality improves with per-building compute: the strongest frontier agent with more refinement turns achieves the highest visual fidelity.
However, this per-building cost is prohibitive at city scale, where the agent must author thousands of buildings.  To this end, we propose \emph{harness evolving} as a strategy to transfer the \emph{strong} frontier agent's capabilities to a lower-cost, lower-capability \emph{base} model that would otherwise lack the ability to author complex 3D architectural structures from scratch.
Observing that buildings within a city often share recurring architectural components, which our hierarchy cleanly decouples from coarse massing, we run both an expensive \textit{strong} configuration and a cheap \textit{base} configuration on a small subset of buildings. Each pair reveals what the base agent fails to build, and an evolving agent can distills and merges novel and recurring structures from the strong runs into a library of tested, reusable skill functions~\cite{wang2023voyager,lu2026aspire,shi2026skill}. Equipped with this evolved harness, the cheap base model inherits these structural skills and can efficiently reconstruct the entire city district.

We validate our system across thousands of buildings in modern cities, demonstrating faithful and realistic 3D building reconstruction at city scale~(Fig.~\ref{fig:teaser}). To summarize our main contributions:
\begin{itemize}
    \item We build a domain harness that automatically retrieves and grounds multi-modal data from map locations and structures code generation with a hierarchical building SDK and closed-loop verifying checks.
    \item We propose harness evolving to distill and merge reusable structural skills from strong agent runs, enabling a cheap agent to inherit complex architectural components at a fraction of the cost.
\end{itemize}
Through experiments we demonstrate our agentic system outperforms bare coding agents while scaling near-frontier reconstruction quality across an entire urban district.
\section{Related Work}
\label{sec:related}

\boldparagraph{City-scale Reconstruction}
Early work on city-scale 3D reconstruction approached the problem through structure-from-motion~(SfM), multi-view stereo, and aerial LiDAR scanning to recover urban geometry from large image collections or point clouds~\cite{agarwal2011building,schonberger2016structure,lafarge2012creating,musialski2013survey}. Following the advent of neural radiance fields~\cite{mildenhall2021nerf} and 3D Gaussian splatting~\cite{kerbl20233d}, this line of research was extended to large-scale urban neural reconstruction~\cite{tancik2022block,turki2022mega,rematas2022urban,guo2023streetsurf,kerbl2024hierarchical} and generative city modeling~\cite{chen2023scenedreamer,xie2024citydreamer,shang2024urbanworld,wang2026urbanworld2}. However these methods are geared towards novel-view synthesis applications rather than generating complete functional environments.

An alternative paradigm relies on procedural modeling and shape grammars~\cite{parish2001procedural,wonka2003instant,muller2006procedural}, which recent works~\cite{raistrick2023infinite,osm2world} have scaled to large scenes. Recent concurrent works have begun exploring multi-modal agents for urban modeling~\cite{liu2026imagine,sun2026citycode,kanna2026svi2lod3}, yet they remain limited to generating synthetic layouts, coarse massing blocks, or isolated facade elements from a specific modality. We instead combine multi-modal data to reconstruct each real building from its massing down to its operable parts.

\boldparagraph{3D Modeling with Coding Agents}
Representing 3D scenes and assets as executable code has gained significant traction with advances in coding agents. Early LLM-based works~\cite{feng2023layoutgpt,kumaran2023scenecraft,yang2024holodeck,zhang2025scene,sun20253d} primarily focus on generating scene layouts or invoking predefined procedural functions from text prompts. Subsequent approaches~\cite{huang2024blenderalchemy,dai2026meshcoder,yin2026vision} extend code generation to broader 3D modeling tasks and incorporate iterative visual feedback for more stable, closed-loop refinement.
Because code can naturally encode part hierarchies and kinematic graphs, recent works have further applied coding agents towards articulated 3D modeling~\cite{zhou2026articraft,shui2026articulated,lyu2026rfw,huang2026litereality}, coupling code synthesis with execution and visual verifiers to generate articulated objects for indoor scenes. Reconstructing real-world city buildings poses fundamentally different challenges, as buildings span multiple architectural scales and must be inferred from noisy, uncalibrated in-the-wild evidence. 
To address these challenges, our harness automatically grounds multi-modal urban data and equips the agent with a hierarchical building SDK and closed-loop verifier checks to reliably reconstruct articulated real-world buildings.

\boldparagraph{Agent Harnesses and Skill Distillation}
A coding agent's capabilities are heavily shaped by the surrounding harness~\cite{yao2022react,shinn2023reflexion,yang2024swe,wang2025openhands}, including its action space, domain interfaces, and verification loop. In 3D code generation, recent benchmarks~\cite{gao20263dcodebench,liu20263dharnessbench,wang20263dcodeedit} similarly demonstrate that equipping agents with domain tools like active visual feedback can substantially improve 3D reconstruction quality across different backbone models.

Beyond static harnesses, agents can accumulate reusable knowledge as dynamic harness components. Building on library learning in program synthesis~\cite{ellis2021dreamcoder,grand2024lilo}, various agent frameworks~\cite{wang2023voyager,zheng2025skillweaver,lu2026aspire,ma2026skillclaw} propose to continually archive verified code routines into a growing skill library for different domains. On the other hand, recent skill distillation methods~\cite{shi2026skill,xu2026multi,li2026pando,chen2026repo} show the possibility to transfer capabilities from expensive frontier models to lightweight agents by distilling trajectories into reusable workflows. In our task, however, the core bottleneck for a low-cost model is its limited geometric expressiveness when authoring complex 3D architecture structures. Our harness evolving mechanism addresses this by distilling recurring 3D architectural structures from strong agent runs into parameterized and verified structural skills, directly expanding the performance of a low-cost agent so it can reconstruct complex, diverse buildings at large city scale.

\section{Method}
\label{sec:method}

\begin{figure*}[t]
  \centering
  \includegraphics[width=\linewidth]{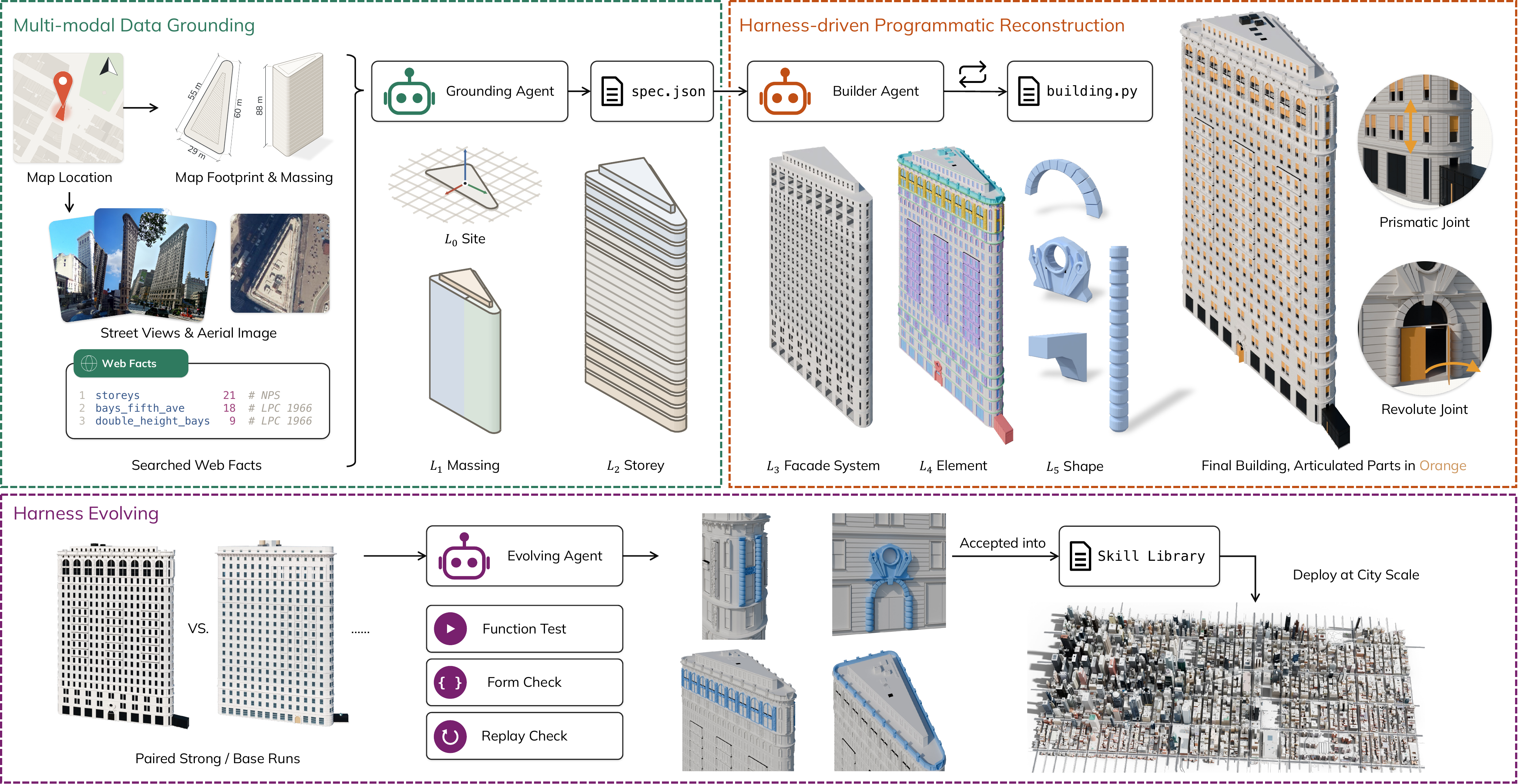}
  \caption{\textbf{Overview of our framework.} From a building's map location, the grounding agent compiles retrieved multi-modal data into a specification that fixes the coarse structure. The builder agent then iteratively writes the details, yielding an articulated building. Harness evolving distills skills from paired \emph{strong} and \emph{base} runs, which can be used at large city scale.}
  \label{fig:overview}
\end{figure*}

Given a target urban region $\mathcal{R}$ specified as a set of building map locations $\{x_i\}$, our goal is to reconstruct each real-world building $x$ as a simulation-ready, articulated 3D digital twin $a = (\mathcal{M}, \mathcal{J})$, consisting of semantic mesh parts $\mathcal{M}$ connected by kinematic joints $\mathcal{J}$~(exported as URDF and meshes). Rather than predicting raw 3D geometry in a single forward pass, we formulate this building reconstruction as an iterative program synthesis problem~\cite{zhou2026articraft}. Each building asset $a$ is defined by an executable Python program $y$ (\texttt{building.py}) authored by a coding agent $\mathcal{A}$ operating inside a domain harness $\mathcal{H} = (\mathcal{G}, \mathcal{S}, \mathcal{V}, \mathcal{L})$, where each component is defined below.

As illustrated in Fig.~\ref{fig:overview}, our framework operates in three stages:
\textbf{Multi-modal data grounding}~(Sec.~\ref{sec:grounding}), where the grounding module $\mathcal{G}$ automatically retrieves heterogeneous data for $x$, forms the evidence $\mathcal{E}(x)$, and compiles a formal specification $z = \mathcal{G}(\mathcal{E}(x))$ that settles the coarse geometry.
\textbf{Programmatic reconstruction}~(Sec.~\ref{sec:harness}), where the agent iteratively edits the program $y$ using a hierarchical building SDK $\mathcal{S}$ and receives structured execution and visual feedback from a closed-loop verifier $\mathcal{V}$. Finally, \textbf{Harness evolving}~(Sec.~\ref{sec:evolve}), which distills reusable structural skills $\mathcal{L}^*$ from a small set of expensive frontier agent runs so that a cost-efficient base agent can scalably reconstruct thousands of buildings across $\mathcal{R}$.
Here a skill is not text instruction but executable code: one Python file whose parameterized entry function builds one recurring architectural structure or shape, like a cornice or a fire escape.

\subsection{Multi-Modal Data Retrieval and Grounding}
\label{sec:grounding}

\boldparagraph{Automated Evidence Retrieval}
Because no single data source captures the complete 3D geometry and semantics of a real-world building, our system automatically retrieves multi-modal public evidence starting solely from the building's map coordinate $x_i$, given as latitude and longitude. Specifically, the current retrieval pipeline queries four complementary modalities:
(i)~the OpenStreetMap~(OSM)~\cite{haklay2008openstreetmap} for building's footprint polygon $P_{\text{osm}} \subset \mathbb{R}^2$, height tags, and surveyed building-part sub-polygons;
(ii)~posed street images $\mathcal{I}_{\text{street}}$ extracted from $360^\circ$ panoramas in Mapillary~\cite{mapillary}, each associated with a camera pose $\pi_k$;
(iii)~the aerial photo $I_{\text{aerial}}$ from public sources~\cite{naip,nysortho}, which uniquely disambiguates roof topology and inner courtyards;
and (iv)~searched web facts $\mathcal{F}_{\text{web}}$, obtained via LLM queries with search tools that extract architectural descriptions and numeric attributes such as heights and storey counts.

To ensure cross-modal reliability, the agent further filters all retrieved imagery, discarding occluded, indoor, or mismatched views and refining the camera poses $\pi_k$. All aforementioned data then form the multi-modal evidence:
\begin{equation}
  \mathcal{E}(x) = \bigl\{ P_{\text{osm}},\, \{(I_k, \pi_k)\}_{k=1}^{K_{\text{img}}},\, I_{\text{aerial}},\, \mathcal{F}_{\text{web}} \bigr\}.
  \label{eq:dossier}
\end{equation}
During subsequent code generation, the builder agent may issue on-demand web or image queries under a strict budget to append newly retrieved data to $\mathcal{E}(x)$.

\boldparagraph{Coarse Building Specification}
Empirically, we find that directly exposing raw multi-modal evidence $\mathcal{E}(x)$ to a coding agent often leads to severe geometric inconsistencies. To prevent this, our harness decomposes a building into a six-level hierarchy $(L_0, \dots, L_5)$~(Fig.~\ref{fig:overview}) and compiles $\mathcal{E}(x)$ into a structured specification $z = (L_0, L_1, L_2)$ that fixes the first three levels before any code is written:
\begin{itemize}
  \item $L_0$: \textit{Site}, the metric footprint polygon $P_{\text{osm}}$ and building's local coordinate frame;
  \item $L_1$: \textit{Massing}, a partition of the footprint into vertical volumetric zones with explicit base and roof heights;
  \item $L_2$: \textit{Storey}, vertical bands of floors with defined heights and repetition counts.
\end{itemize}
Specifically, we first directly construct a draft specification $z_0$ from the map's surveyed building parts and tags. Then the agent proposes a revised $z$ based on the imagery and facts in $\mathcal{E}(x)$, and inconsistencies from $z_0$. 

\subsection{Harness-driven Programmatic Reconstruction}
\label{sec:harness}

\boldparagraph{Hierarchy SDK $\mathcal{S}$}
Each building asset $a$ is defined by a Python program $y$, namely \texttt{building.py}, exposing two entries: \texttt{build\_building()} to construct the articulated 3D model of the building, and \texttt{run\_tests()} to execute building specific assertions. 

Following the six-level hierarchy, the SDK initializes the coarse structure $z=(L_0, L_1, L_2)$ as hollow storey shells with interior floor slabs. The coding agent then authors code for the remaining three levels:
\begin{itemize}
    \item $L_3$: \textit{Facade system}, specifying the spatial layout and rhythm of elements across building elevation;
    \item $L_4$: \textit{Elements}, representing self-contained architectural structures, \eg cornices, fire escapes;
    \item $L_5$: \textit{Shapes}, the solid forms of individual parts.
\end{itemize}
A strict hierarchical rule then governs the process: a defect at level $L_k$ must be resolved at $L_k$ instead of $L_{>k}$, \eg an incorrect window rhythm shouldn't be fixed by tweaking pillar geometry at $L_5$.
Beneath all levels, $\mathcal{S}$ provides a geometry kernel for the agent: primitives such as boxes and cylinders, and operations such as extrusions, sweeps and booleans. Under this setting, any specific structures must either be programmed from scratch using existing SDK or invoked from an evolved skill library $\mathcal{L}$~(Sec.~\ref{sec:evolve}).

\boldparagraph{Closed-Loop Verification $\mathcal{V}$}
Rather than generating $y$ in one shot, the harness calls the agent iteratively to edit the code, compile the asset, and repair defects based on structured feedback~\cite{zhou2026articraft}. At iteration $t$, the verifier $\mathcal{V}$ executes program $y_t$ to produce candidate asset $a_t$ and feedback $s_t$ given initial specification and evidence:
\begin{equation}
  (a_t, s_t) = \mathcal{V}\bigl(y_t, z, \mathcal{E}(x)\bigr),
  \label{eq:agent_verify}
\end{equation}
and the agent $\mathcal{A}$ edits the program given all previous traces:
\begin{equation}
  y_{t+1} = \mathcal{A}\bigl(\mathcal{E}(x), z, \mathcal{L}, \{(y_\tau, s_\tau)\}_{\tau=1}^t\bigr).
  \label{eq:agent_loop}
\end{equation}
Notably, the returned feedback $s_t = (s_t^{\text{geo}}, s_t^{\text{vis}})$ consists of two parts.
$s_t^{\text{geo}}$ flags code-level compilation errors, and geometric errors such as floating parts and penetrations. On the other hand, $s_t^{\text{vis}}$ corresponds to visual comparison between building renderings and images in evidence.

In practice, before editing code, the agent must submit an explicit text plan, which improves the reliability of the process. The iterative loop in Eq.~\ref{eq:agent_loop} terminates at step $T$ only when $s_T^{\text{geo}}$ is free of errors and all planned steps have been achieved.

\boldparagraph{Optional Visual Refinement Stage}
While the aforementioned agent pipeline suffices for standard runs, inspired by recent advances in agentic 3D modeling~\cite{2026blendermcp,2026img2threejs}, we append an optional stage to maximize visual fidelity by local refinement. 
Whereas $s_t^{\text{vis}}$ reads whole building renders and mainly catches global errors, fine local defects are barely visible at that scale.
Given the output $a_T$ from the previous process, an independent vision-language model~(VLM) inspects wide and close-up renders against the reference photos, and proposes a set of localized visual defects $\Delta = \{\delta_m\}_{m=1}^M$, each paired with a high-resolution reference crop. Another coding agent then addresses each defect $\delta_m$ sequentially by authoring a modular function inside $y$. Each added function is independently tested for compilation, and another stateless VLM re-evaluates $\Delta$ after each round until all defects are resolved or the budget is reached.

\begin{figure*}[t]
  \centering
  \includegraphics[width=\linewidth]{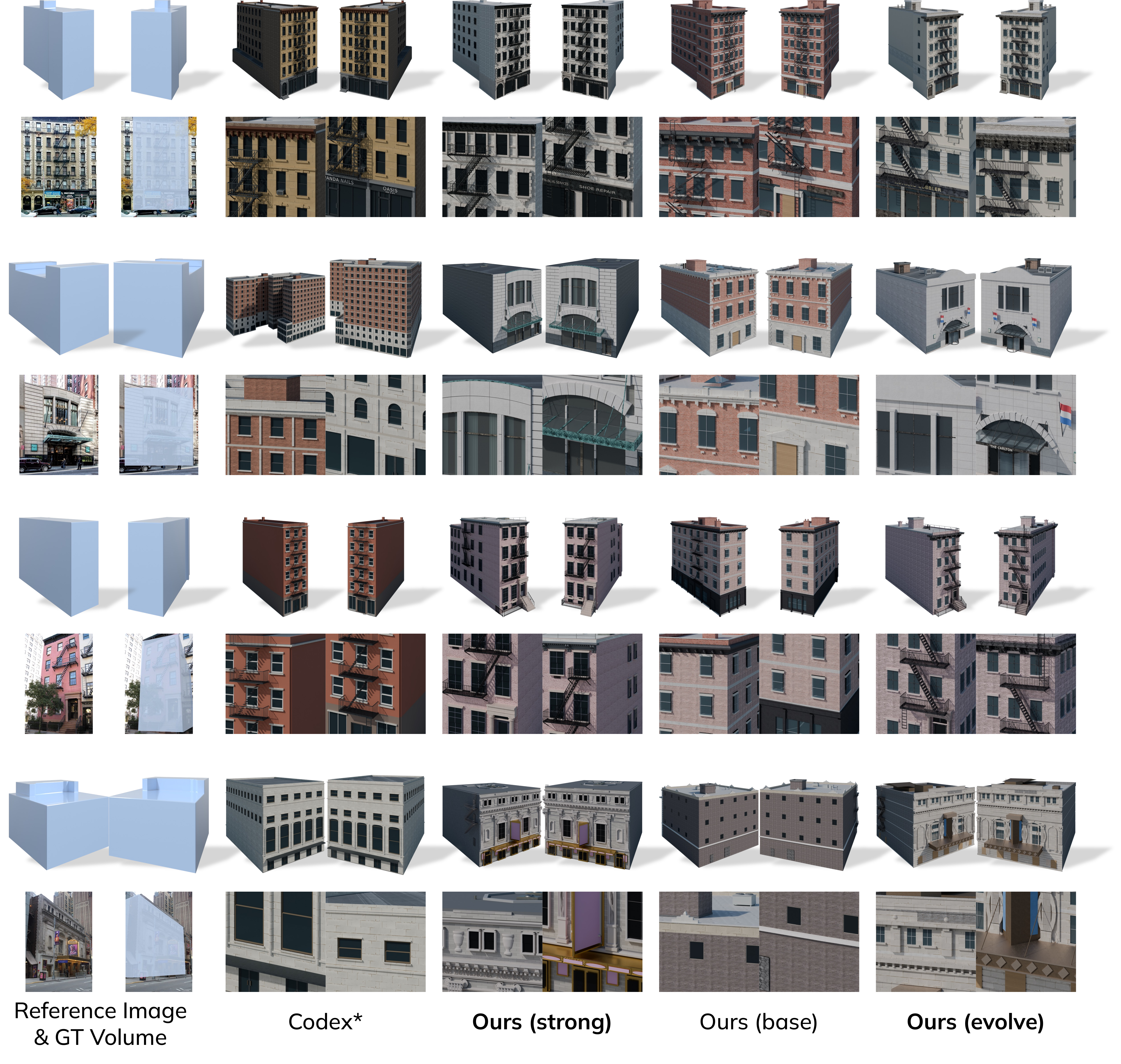}
  \vspace{-1em}
  \caption{\textbf{Qualitative comparison.} Each building shows two views~(top) and close-ups~(bottom) results from different methods, next to a reference photo and the ground-truth volume.}
  \label{fig:qual}

  \vspace{-1.5em}
\end{figure*}

\subsection{Harness Evolving}
\label{sec:evolve}

Running our harness with a frontier coding agent and visual refinement~(\emph{strong} runs) yields highly detailed and realistic buildings, but its computational cost is prohibitive for a city district of thousands of buildings. Conversely, running a lightweight model in a single stage~(\emph{base} runs) is cost-efficient but struggles to author complex architectural structures from scratch. Crucially, our six-level building hierarchy makes it possible to bridge this gap through skill distillation: because the grounded specification $z = (L_0, L_1, L_2)$ already locks each building's coarse geometry and isolates self-contained architectural structures at level $L_4$~(decoupled from building-specific layouts at $L_3$), even the cheap \emph{base} model reliably reconstructs the coarse massing, while the advantage of \emph{strong} runs is concentrated in reusable $L_4$ structures and $L_5$ shapes. Since buildings within a city can share a common architectural vocabulary, we propose \emph{harness evolving} to distill these recurring structures from a small set of paired strong and base runs directly into a reusable skill library $\mathcal{L}^*$ for the base runs on large city scale.

\boldparagraph{Cross-Building Skill Distillation and Merging}
We execute both the strong and base configurations on a small subset of $N$ buildings $\mathcal{R}_{\text{evo}} = \{x_i\}_{i=1}^N$ (with $N \ll |\mathcal{R}|$). An automated, LLM-free pre-pass extracts the pool of all candidate functions authored across the strong programs and refinement rounds:
\begin{equation}
  \mathcal{F}_{\text{cand}} = \bigcup_{i=1}^{N} \mathrm{Funcs}\bigl(y_i^{\text{strong}}\bigr),
  \label{eq:cand_pool}
\end{equation}
and organizes $\mathcal{F}_{\text{cand}}$ across buildings mainly by function names. An evolving agent then processes $\mathcal{F}_{\text{cand}}$ along with the paired run traces. Paired traces on the same building reveal which structures the base agent fails to build on its own, telling the evolving agent where distilled skills help most. Every candidate $f \in \mathcal{F}_{\text{cand}}$ must be accounted for with a decision: it is either declined with a specific reason 
or folded into a reusable $L_4$ or $L_5$ structural skill $g_k( \theta)$.

A central insight of our method is that \emph{cross-building merging} is essential for skill transferability: functions largely copied from individual buildings encode specific and narrow information, whereas merging implementations of the same architectural concept, \eg cornices, fire escapes, storefronts, across a cluster of strong runs yields a much more generalizable abstraction. Each merged skill $g_k$ encapsulates internal part hierarchies and rules while exposing only photo-observable parameters $\theta$ like repetition counts, primary dimensions in storey and bay units, etc. 

\boldparagraph{Independent Acceptance Gates}
No distilled skill is accepted by the evolving agent alone. A skill $g_k$ enters $\mathcal{L}^*$ only if it passes three automated gates: a \emph{function test} runs $g_k$ on a fixed synthetic test building shared by all skills and requires a clean compile, no floating parts and collision-free joints; a \emph{form check} statically verifies the code format and rejects fixed values; and a \emph{replay check} swaps $g_k$ into a copy of a strong program it merges and requires a clean compile and visual agreement with the original rendering.


\subsection{City Scale Deployment}
Once harness evolving completes on $\mathcal{R}_{\text{evo}}$, the resulting package is appended to the base harness. When reconstructing any building $x \in \mathcal{R}$, the \textit{base} run then searches, previews, and commits to relevant skills from $\mathcal{L}^*$ during its planning phase. Finally, to assemble a complete urban district, we combine the reconstructed buildings with two street-level layers, including the geometry and appearance of roads and urban decorative objects. Both layers are also represented through code, and we design a relatively simple agent harness to construct these components given map locations. 
Please refer to the Appendix for more details.

\section{Experiments}
\label{sec:exp}

\newcommand{\nPlanBuildings}{3{,}788}
\newcommand{\planAreaKm}{4.0}
\newcommand{\nSetA}{50}
\newcommand{\nNamedA}{20}
\newcommand{\nSetB}{50}
\newcommand{\nNamedB}{8}
\newcommand{\evoPairs}{50}

\begin{figure}[t]
  \centering
  \includegraphics[width=\linewidth]{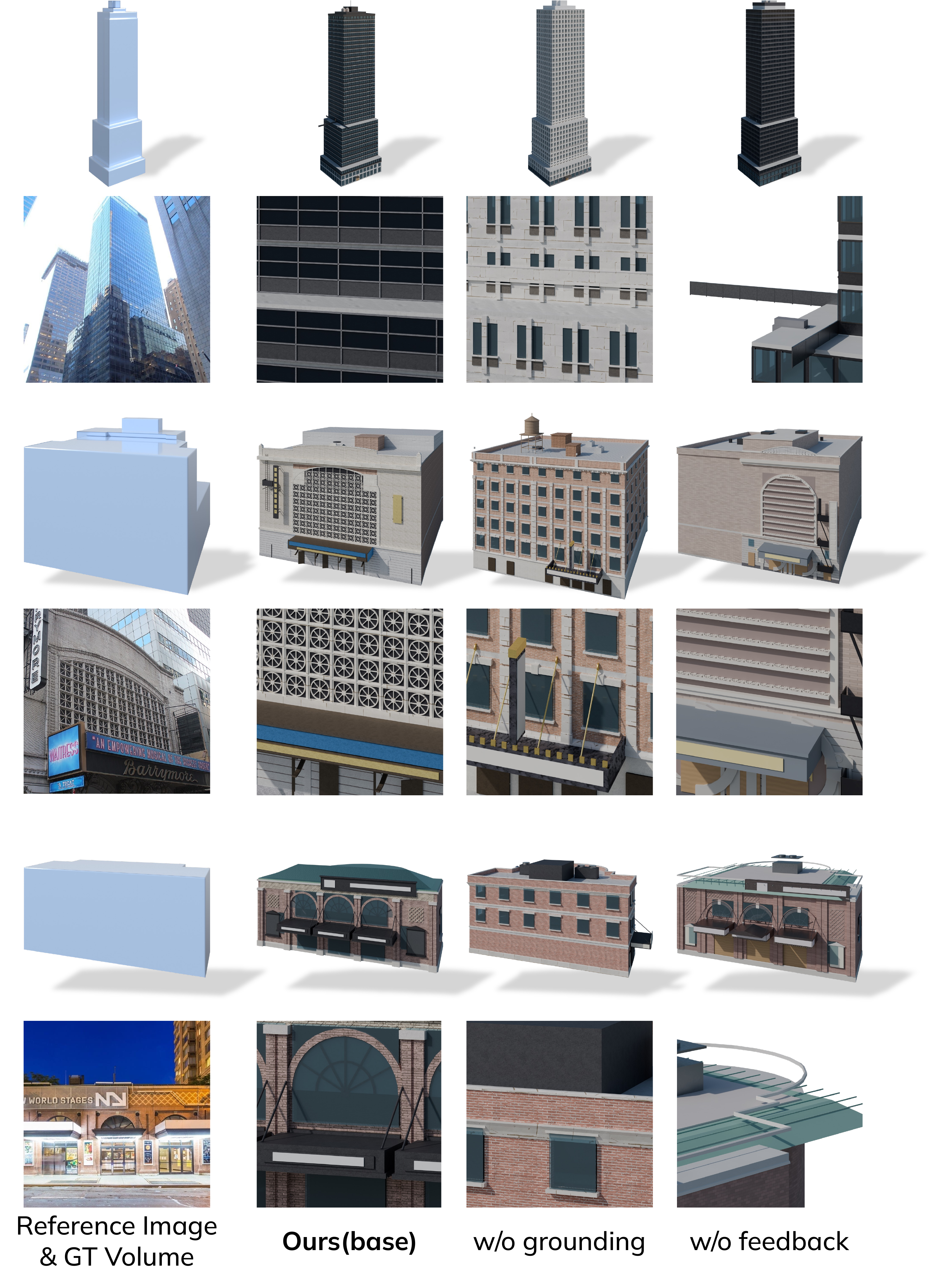}
  \caption{\textbf{Qualitative ablation.} Our full harness against removing multi-modal data grounding or feedback, with a global view and a close-up view for each building.}
  \label{fig:ablation}
  \vspace{-1.5em}
\end{figure}

\boldparagraph{Experimental setup}
We evaluate our system on a $4$ km$^2$ district of Midtown Manhattan area containing $3788$ OpenStreetMap buildings~\cite{haklay2008openstreetmap}. For controlled evaluations, we sample two disjoint subsets: \emph{Set A}, $50$ buildings spanning diverse architectural styles, used for harness evolving, and \emph{Set B}, 
another $50$ buildings held out for testing. Our \emph{strong} configuration uses GPT-6 Astra~\cite{OpenAI2026gpt6} in the harness with two-stage visual refinement; our \emph{base} configuration uses a much cheaper model, Gemini 3.8 Flash, with the proposed harness through API calls. Harness evolving invokes a single Codex call on the $50$ paired strong and base runs of Set A, and \emph{evolve} denotes the base configuration equipped with the resulting evolved harness. 

\boldparagraph{Baselines}
To evaluate our domain harness, we mainly compare against a native bare coding agent, Codex$^*$. It runs the same Astra model and uses similar per-building compute budget as our \textit{strong} configuration, with each building's street address and standard geometry libraries given, but without our harness. We further align each of its outputs to the ground-truth footprint center prior to evaluation. 

\boldparagraph{Metrics}
We evaluate geometric accuracy against the NYC 3-D Building Model~\cite{barbosa2014structured} using 3D volume IoU and 2D footprint IoU over all buildings present in the ground truth. Because the ground-truth models are mostly coarse, we further measure geometric expressiveness via shape diversity~\cite{jost2007partitioning}, reported both as the average per building~(\emph{bldg.}) and across the entire building set~(\emph{set}). To evaluate perceptual quality, we use a VLM ranking judge, which has been shown to align closely with human perception~\cite{shen20264dcodebench}. Given fixed-view renderings of each building, the VLM ranks methods across three criteria: building \emph{realism}, \emph{fidelity} to the reference images, and geometric \emph{detail}. We report the mean rank ($\text{mean}_{\pm\text{std}}$ over five shuffled trials, lower is better), and the pairwise preference rate at city scale. Computation cost is reported in USD and million tokens per building. 

Full details on implementation, baseline setup and metric definition
are provided in Appendix.

\subsection{Main Results}
\label{sec:results}

\begin{table}[t]
  \centering
  \scriptsize
  \setlength{\tabcolsep}{1.8pt}
  \resizebox{\linewidth}{!}{
\begin{tabular}{@{}l ccccccccc@{}}
\toprule
 & \multicolumn{2}{c}{IoU$\uparrow$} & \multicolumn{2}{c}{Shape div.$\uparrow$} & \multicolumn{3}{c}{VLM rank$\downarrow$} & \multicolumn{2}{c}{Cost$\downarrow$} \\
\cmidrule(lr){2-3} \cmidrule(lr){4-5} \cmidrule(lr){6-8} \cmidrule(lr){9-10}
Method & 3D & 2D & bldg. & set & Real. & Fid. & Det. & \$ & Tok. \\
\midrule
\multicolumn{10}{@{}l}{\emph{Set A (evolve set)}} \\
Codex$^*$ & 0.704 & 0.759 & 16.2 & 44.3 & 2.34$_{\pm.07}$ & 2.84$_{\pm.07}$ & 2.60$_{\pm.02}$ & 19.40 & 12.14 \\
Ours: base & 0.782 & 0.874 & 14.9 & 45.3 & 3.15$_{\pm.04}$ & 3.30$_{\pm.03}$ & 3.05$_{\pm.07}$ & 1.61 & \textbf{4.71} \\
Ours: evolve & 0.833 & 0.912 & 23.0 & 72.8 & 2.68$_{\pm.10}$ & 2.48$_{\pm.07}$ & 2.49$_{\pm.05}$ & \textbf{1.48} & 5.63 \\
Ours: strong & \textbf{0.865} & \textbf{0.926} & \textbf{24.6} & \textbf{75.9} & \textbf{1.83}$_{\pm.07}$ & \textbf{1.39}$_{\pm.04}$ & \textbf{1.87}$_{\pm.05}$ & 21.77 & 14.59 \\
\midrule
\multicolumn{10}{@{}l}{\emph{Set B (held out)}} \\
Codex$^*$ & 0.794 & 0.853 & 17.5 & 41.1 & 2.37$_{\pm.05}$ & 2.73$_{\pm.05}$ & 2.47$_{\pm.02}$ & 18.35 & 11.45 \\
Ours: base & 0.778 & 0.878 & 14.4 & 39.1 & 3.27$_{\pm.05}$ & 3.44$_{\pm.05}$ & 3.23$_{\pm.03}$ & 1.70 & \textbf{4.73} \\
Ours: evolve & 0.824 & 0.938 & 20.3 & 57.0 & 2.64$_{\pm.04}$ & 2.41$_{\pm.04}$ & 2.49$_{\pm.02}$ & \textbf{1.58} & 5.86 \\
Ours: strong & \textbf{0.856} & \textbf{0.939} & \textbf{21.5} & \textbf{68.0} & \textbf{1.71}$_{\pm.09}$ & \textbf{1.42}$_{\pm.05}$ & \textbf{1.80}$_{\pm.05}$ & 20.22 & 13.33 \\
\bottomrule
\end{tabular}
}
  \caption{
\textbf{Quantitative comparison on Set A and held-out Set B.} Codex$^*$ is a budget-matched bare coding agent; \emph{base}, \emph{evolve} and \emph{strong} are our harness configurations. VLM ranks are among the four methods of each set (mean$_{\pm\text{std}}$ over five trials); cost is USD and million tokens per building.}
  \label{tab:main}
\end{table}

\begin{figure*}[t]
  \centering
  \includegraphics[width=\linewidth]{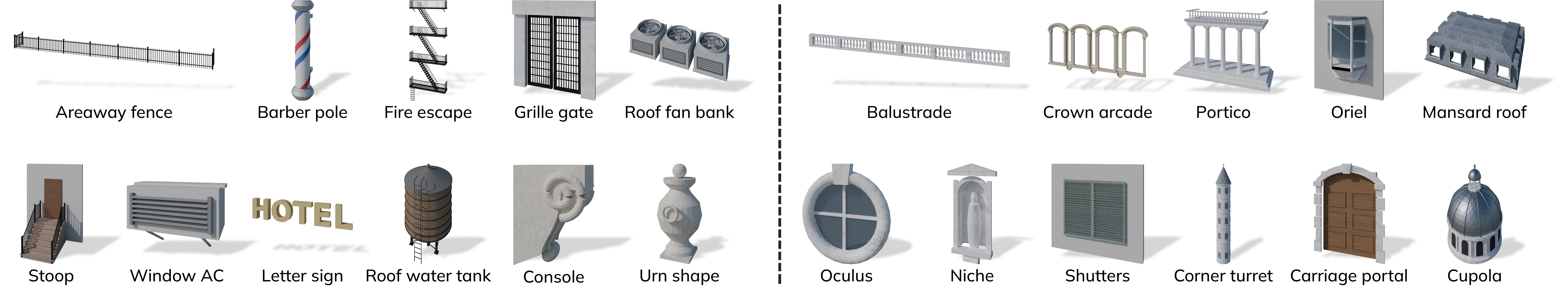}
  \vspace{-2em}
  \caption{\textbf{Skill libraries of two cities.} Example skills from the libraries evolved on New York pairs~(left) and Paris pairs~(right).}
  \label{fig:skill_vis}
  \vspace{-1em}
\end{figure*}

\boldparagraph{Effectiveness of the harness}
We compare our harness configurations against the bare coding agent \emph{Codex$^*$} in Fig.~\ref{fig:qual} and Tab.~\ref{tab:main}. Despite operating at the same compute budget and receiving location alignment, \emph{Codex$^*$} achieves substantially lower 3D and 2D IoU than \emph{strong} across both sets, and falls well behind \emph{evolve} at a fraction of the cost. In the output of \emph{Codex$^*$}, a few repeated primitives dominate its meshes, yielding lower per-building and set-level shape diversity than \emph{evolve} and \emph{strong}. Visually, as seen in Fig.~\ref{fig:qual}, \emph{Codex$^*$} tends to produce generic shapes for many diverse parts, and also can make mistakes in the overall building, whereas our system accurately recovers both the coarse ground-truth massing and local details, leading the VLM to rank \emph{strong} best across all criteria.

\boldparagraph{Effectiveness of harness evolving}
As shown in Tab.~\ref{tab:main}, equipping the low-cost \emph{base} model with the evolved harness~(\emph{evolve}) consistently boosts performance across both Set A and held-out Set B at slightly lower cost, with gains on unseen Set B buildings mirroring those on Set A. Moreover, \emph{evolve} elevates \emph{base}'s per-building and set-level shape diversity toward \emph{strong}'s level and consistently outperforms \emph{base} across all three VLM criteria. Fig.~\ref{fig:qual} shows how distilled skills expand the expressiveness of the low-cost model: while \emph{base} captures the coarse massing with relatively plain facades, \emph{evolve} has the capability to reconstruct detailed structures such as multi-tier fire escapes, ground-floor storefronts, and also the complex facade structure, closely approaching \emph{strong}. Note in rare cases like in the first building of Fig.~\ref{fig:qual}, the \emph{base} tries to generate a fire escape, but with clear artifacts.

\begin{table}[t]
  \centering
  \scriptsize
  \resizebox{\linewidth}{!}{


\begin{tabular}{@{}l ccccccccc@{}}
\toprule
 & \multicolumn{2}{c}{IoU$\uparrow$} & \multicolumn{2}{c}{Shape div.$\uparrow$} & \multicolumn{3}{c}{Preferred over base~(\%)$\uparrow$} & \multicolumn{2}{c}{Cost$\downarrow$} \\
\cmidrule(lr){2-3} \cmidrule(lr){4-5} \cmidrule(lr){6-8} \cmidrule(lr){9-10}
Method & 3D & 2D & bldg. & set & Real. & Fid. & Det. & \$ & Tok. \\
\midrule
base & 0.765 & 0.881 & 15.9 & 50.2 & -- & -- & -- & 2.14 & 5.19 \\
evolve & \textbf{0.782} & \textbf{0.906} & \textbf{20.7} & \textbf{64.1} & \textbf{78} & \textbf{70} & \textbf{76} & \textbf{1.77} & \textbf{4.45} \\
\bottomrule
\end{tabular}

}
  \caption{\textbf{City-scale reconstruction.} Both \emph{base} and \emph{evolve} reconstruct the whole Midtown Manhattan district. Preferred over base: share of buildings on which the VLM ranks \emph{evolve} above \emph{base}.}
  \label{tab:city}
  \vspace{-2em}
\end{table}

\boldparagraph{City-scale reconstruction}
We further deploy \emph{evolve} and \emph{base} to reconstruct all $3788$ buildings across the Midtown Manhattan district, composed with our road network and urban object layers in Fig.~\ref{fig:teaser}. In Tab.~\ref{tab:city}, across the full district, \emph{evolve} outperforms \emph{base} in 3D and 2D IoU, substantially increases both per-building and district-wide shape diversity, and requires even lower cost. In pairwise VLM evaluations, \emph{evolve} is preferred over \emph{base} on a clear majority of buildings across realism, fidelity, and detail.

\subsection{Ablation Studies}
\label{sec:ablation}

\begin{table}[t]
  \centering
  \scriptsize
  \setlength{\tabcolsep}{1.8pt}
  \resizebox{\linewidth}{!}{

\begin{tabular}{@{}l r ccccccc@{}}
\toprule
 & & \multicolumn{2}{c}{IoU$\uparrow$} & \multicolumn{3}{c}{VLM rank$\downarrow$} & \multicolumn{2}{c}{Cost$\downarrow$} \\
\cmidrule(lr){3-4} \cmidrule(lr){5-7} \cmidrule(lr){8-9}
Library & Skills & 3D & 2D & Real. & Fid. & Det. & \$ & Tok. \\
\midrule
evolve & 85 & 0.820 & \textbf{0.934} & \textbf{1.74}$_{\pm.06}$ & \textbf{1.75}$_{\pm.03}$ & \textbf{1.70}$_{\pm.04}$ & \textbf{1.58} & \textbf{5.86} \\
evolve-less & 368 & 0.788 & 0.893 & 2.08$_{\pm.07}$ & 2.08$_{\pm.07}$ & 2.13$_{\pm.07}$ & 3.16 & 10.85 \\
evolve-copy & 1{,}421 & \textbf{0.821} & 0.904 & 2.19$_{\pm.09}$ & 2.17$_{\pm.06}$ & 2.17$_{\pm.05}$ & 3.43 & 13.36 \\
\bottomrule
\end{tabular}
}
  \caption{\textbf{Ablation on how to evolve.} Each row equips the \emph{base} agent with a library built from the same Set A candidates and is evaluated on held-out Set B. Skills is the library size.}
  \label{tab:merge}
  \vspace{-2em}
\end{table}

\boldparagraph{How to distill skills in harness evolving}
To study how to perform skill distillation effectively in harness evolving, we compare three strategies for constructing a skill library from the same Set A candidate pool in Tab.~\ref{tab:merge}: inspecting candidates globally across all buildings~(\emph{evolve}), processing buildings in isolated batches~(\emph{evolve-less}), and directly importing all valid candidate functions without evolving~(\emph{evolve-copy}). Inspecting candidates across all buildings in \emph{evolve} encourages cross-building consolidation, yielding far fewer yet highly merged skill functions ($85$ skills, vs.\ $368$ in \emph{evolve-less} and $1421$ in \emph{evolve-copy}). As shown in Tab.~\ref{tab:merge}, this compact, highly merged library achieves the best VLM rankings across all criteria, and roughly half the inference cost of both variants. The skill-reuse statistics in Tab.~\ref{tab:transfer} confirm why: highly merged skills are broadly reusable on unseen buildings, called on 98\% of the buildings, averaging $17.3$ skill calls per building. 
In contrast, the less merged skills of \emph{evolve-less} and \emph{evolve-copy} are called far less often, on only about half of the buildings.


\boldparagraph{Harness component ablations}
We further ablate the core components of our base harness at city scale in Fig.~\ref{fig:ablation} and Tab.~\ref{tab:ablation} by removing multi-modal data retrieval~(\emph{w/o grounding}, using map inputs only) or closed-loop verification~(\emph{w/o feedback}, returning only compile signal and errors without checks on geometry or renderings). As seen in Fig.~\ref{fig:ablation}, \emph{w/o grounding} can miss many details, while \emph{w/o feedback} suffers from geometric defects such as floating or penetrating parts. Consequently, pairwise VLM evaluations across the district in Tab.~\ref{tab:ablation} show that the full harness is strongly preferred over both ablated variants across all criteria.

\begin{table}[t]
  \centering
  \footnotesize
  \begin{minipage}[t]{0.50\linewidth}
    \centering
    \setlength{\tabcolsep}{1pt}
    \begin{tabular}{@{}l rrr@{}}
\toprule
Metric & evolve & -less & -copy \\
\midrule
Skills used / bldg. & \textbf{7.5} & 1.0 & 1.4 \\
Bldgs.\ w/ skill (\%) & \textbf{98} & 48 & 50 \\
Skill calls / bldg. & \textbf{17.3} & 1.9 & 2.9 \\
\bottomrule
\end{tabular}
    \caption{\textbf{Skill reuse on held-out set.} Per-building skill use with the different libraries: \emph{evolve}, \emph{evolve-less} and
  \emph{evolve-copy}}
    \label{tab:transfer}
  \end{minipage}\hfill
  \begin{minipage}[t]{0.45\linewidth}
    \centering
    \setlength{\tabcolsep}{2.5pt}


\begin{tabular}{@{}l ccc@{}}
\toprule
 & \multicolumn{3}{c}{Base preferred \ (\%)$\uparrow$} \\
\cmidrule(lr){2-4}
Variant & Real. & Fid. & Det. \\
\midrule
w/o ground. & 75 & 88 & 72 \\
w/o feedback & 69 & 78 & 71 \\
\bottomrule
\end{tabular}

    \caption{\textbf{Ablation on harness components.} Share of buildings where the VLM prefers \emph{base} over each variant.}
    \label{tab:ablation}
  \end{minipage}
  \vspace{-2em}
\end{table}

\subsection{Cross-City Skill Vocabulary}
Inspired by \citet{doersch2015makes}, a city's visual identity is defined not only by its famous landmarks, but by the recurring mid-level architectural elements shared across its streets. Whereas classical visual discovery mines these geographically distinctive patterns as 2D image patches~\cite{doersch2015makes}, our harness evolving naturally serves as a mechanism to discover and distill them as executable 3D structural skills. Running the same evolving pipeline on strong and base pairs from a district in Paris and comparing the result with New York~(Fig.~\ref{fig:skill_vis}) shows that each library captures the signature 3D vernacular of its city: for example, New York pairs yield rooftop water tanks, fire escapes, and stoops~(left), whereas Paris pairs yield structures like mansard roofs, balustrades, and corner turrets~(right). Harness evolving thus provides an automated way to uncover a city's distinctive 3D architectural vocabulary directly from wild multi-modal data.
\section{Conclusion}
\label{sec:conclusion}

We have presented a scalable agentic system that reconstructs real-world cities as executable 3D building programs starting from map locations. Rather than letting the agent write unconstrained code, we equip it with multi-modal grounding, a hierarchical building SDK, and closed-loop verification. Given the same model and budget, this harness recovers shapes and details that a bare coding agent misses. To reach city scale, harness evolving distills a small set of frontier agent runs into skills that a much cheaper model reuses on unseen buildings. The result is a low-cost system that achieves near-frontier reconstruction quality across an entire urban district. Beyond reconstruction, the evolved skill libraries capture each city's distinctive architectural vocabulary.

\section{Limitations and Future Work}
\label{supp:limitations}

\boldparagraph{From buildings to scenes}
Our harness reconstructs a city at the scale of single buildings: each building is one program, and a district is composed of these programs with the road and street-object layers. Inside, a reconstruction stops at the storeys, with floors, openings, doors and windows but no rooms or furniture; outside, neighbouring buildings are reconstructed independently, although they share walls, street frontages and styles. Truly large-scale scenes call for extending the harness in both directions: down to indoor scenes and the objects in them, as the furnished storeys of Sec.~\ref{supp:indoor} illustrate, and up to blocks and street districts reconstructed at once, so that one code representation spans a scene from its rooms to its streets.

\boldparagraph{Beyond one agent model}
Harness evolving tailors the harness to one low-cost agent model: it distills the runs of a strong model into skills, so that the low-cost model reconstructs a whole district at a fraction of the strong model's cost. The skills extend what this model can build, but reading the evidence, composing the skills and writing what no skill covers still rely on its implicit coding capability, so the result remains largely bounded by the agent model we use. A potential direction is to combine agent models at several levels, matched to the levels of granularity in the scene: stronger models where a single decision shapes much of the scene, such as the layout of a block or the facade system of a landmark, and low-cost models for the many buildings and repeated elements below them.

\boldparagraph{Acknowledgments}
We thank Chen Geng, Boyang Deng, Jeff Tan, Haian Jin, Guangzhao He, Charles Herrmann, Hadi Alzayer, Alexander Raistrick and Matt Zhou for their suggestions, comments and constructive discussions.

{
    \small
    \bibliographystyle{ieeenat_fullname}
    \bibliography{main}
}

\clearpage
\setcounter{page}{1}
\appendix

\noindent Please refer to 
our website
for many more visual results. This appendix is organized as follows.

\begin{itemize}
    \item Sec.~\ref{supp:method} details each component of the method.
    \item Sec.~\ref{supp:exp} provides details for the experimental setup and metrics.
    \item Sec.~\ref{supp:results} adds additional qualitative and quantitative results.
    \item Sec.~\ref{supp:discussion} presents discussions on several aspects of this work.
    \item Sec.~\ref{supp:prompts} lists the prompts and code examples.
\end{itemize}  
Readers may zoom in on any image in the appendix to view details clearly.


\section{Additional Method Details}
\label{supp:method}

\subsection{Multi-Modal Evidence Retrieval}
\label{supp:grounding}

\begin{figure*}[t]
  \centering
  \includegraphics[width=\linewidth]{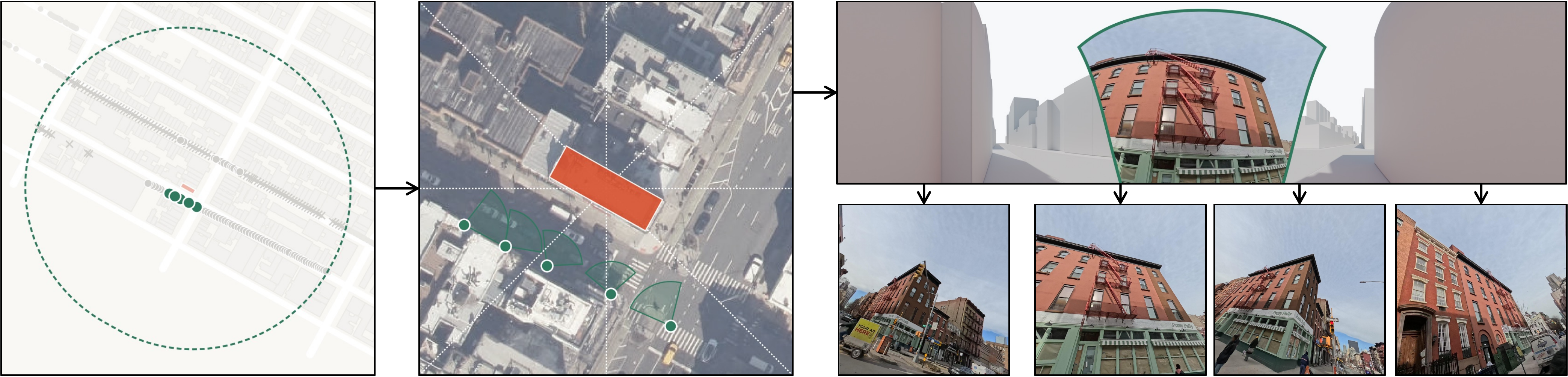}
  \caption{\textbf{Street-view image processing.} Panoramas around a building are first filtered by sector and distance of their viewpoints, then cut into posed crops that face the building to get the undistorted street view images.}
  \label{fig:supp_streetviews}
\end{figure*}

\boldparagraph{Street imagery}
We use Mapillary~\cite{mapillary} as the source for street-level imagery, which contains 360\textdegree{} panoramas and hand-held captures. For each building, indoor and occluded captures are dropped. We keep the best pano per 45\textdegree{} sector around the building within a distance band. Panos are then cropped into undistorted views that face the building upright~(see Fig.~\ref{fig:supp_streetviews} for an illustration of this process).

\boldparagraph{Aerial imagery}
We query the aerial image for each building from the public libraries~\cite{nysortho,naip}, and further increase its brightness before sending to the agents. The aerial image contains correct direction and pixel scale, which are sent to agents to render from a similar aerial view for comparison.

\boldparagraph{Web facts}
Every building is researched using its name and/or the street location. One agent call with search tool returns the web fact data. It contains a short description, a detailed appearance description, and numeric facts~(e.g., plan dimensions, total
and roof height, number of storeys, bays per facade), which are deterministic concepts and can be used as test functions for the final building program. 

\boldparagraph{Web photos}
For some buildings, the web search can also return images. And these web photos usually contain much richer information. A pool of photo candidates is sent to the agent to further reject irrelevant images and keep the image with the most different viewpoint from the existing images.
We repeat this process until a maximum number setting is reached or the web search returns no images.

\boldparagraph{Image vetting}
The grounding agent further checks each image returned from the steps above and discards the ones with occlusion or clearly wrong content. Each kept image is annotated with a rough pose and text description, and this forms the reference set.
Given the budget for agent calls, through the whole process of constructing the building, the agent can further search on web if they think some information is needed.

\boldparagraph{Material colour}
We didn't focus too much on the material design of 3D buildings in this work. From the reference imaget set, the agent is asked to pick pixels on them and enumerate the materials for each selected point, and we keep the pixel values directly as the corresponding colors.

\subsection{Coarse Building Specification}
\label{supp:spec}

\boldparagraph{Specification}
The map data are first drafted into the specification~(\texttt{spec.json}) without agent inference. Every mapped building part becomes a mass zone at its own heights. The plan that the parts leave unmapped, and the space under a raised part, become fill zones at a default height. When the map gives levels but no height, the levels set the height at one storey height, plus any tagged roof.

\begin{figure}[t]
  \centering
  \includegraphics[width=\linewidth]{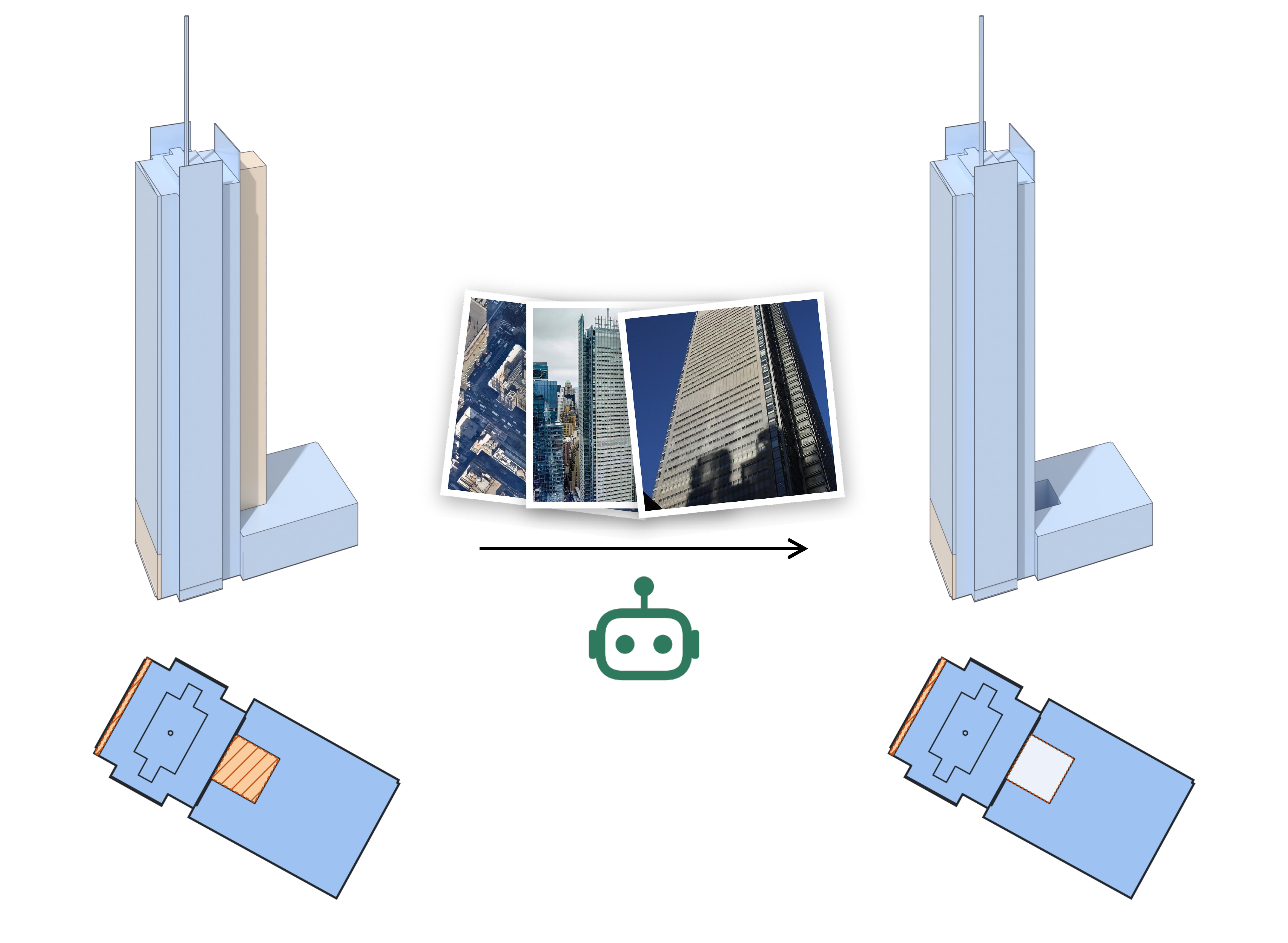}
  \caption{\textbf{Coarse building specification.} Mapped building parts become zones~(left), and the agents can revise the filled zones based on evidence data~(middle), like extruding the wrong tall orange massing showing here~(right).}
  \label{fig:supp_spec}
\end{figure}

\boldparagraph{Revision}
One agent pass revises the draft against the reference photos and the cited facts. Two rules protect the survey: the reader never deletes or moves a certain zone from the map, and its revision is taken only if it resolves more of the specification's consistency issues than it leaves. The harness then builds the massing and the storey system from the specification. Fig.~\ref{fig:supp_spec} illustrates the draft and its revision process.

\begin{figure*}[t]
  \centering
  \includegraphics[width=\linewidth]{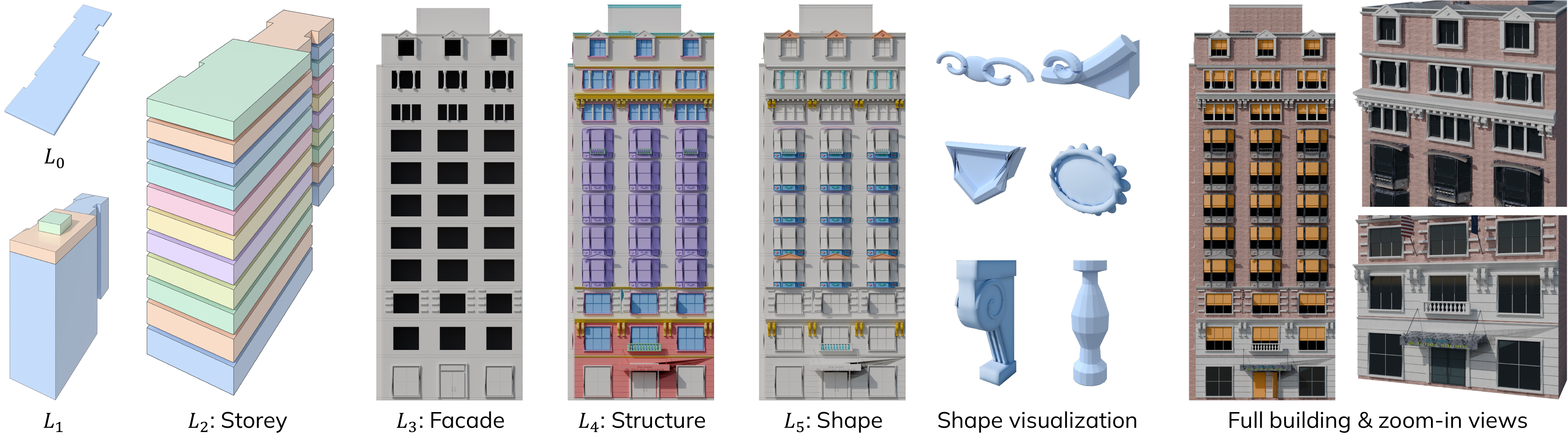}
  \caption{\textbf{The six-level building hierarchy.} The specification fixes $L_0$--$L_2$ of a building, and the agent's program adds $L_3$--$L_5$.}
  \label{fig:supp_levels}
\end{figure*}

\subsection{Building SDK, Compiler and Verifier}
\label{supp:sdk}

\boldparagraph{Levels of one building}
Fig.~\ref{fig:supp_levels} and Fig.~\ref{fig:overview} both show the six levels of the hierarchy on reconstructed building examples: the site, massing zones and storeys defined by the specification~($L_0$--$L_2$), and the facade system, elements and shapes written by the agent ($L_3$--$L_5$).

\boldparagraph{Compiler}
The main entry and definition of one building lies in the program \texttt{building.py} written by the agent. It must contain two functions: \texttt{build\_building()}, which returns the building, and \texttt{run\_tests()}, which returns the agent's own test report. Following Articraft~\cite{zhou2026articraft}, the agent runs its program through the compiler, which executes it, checks the built model and returns structured signals instead of raw logs. One compile runs the following steps in order, and the first step that fails ends the compile with an error:
\begin{enumerate}
  \item \textit{Imports}: the program may import only the builder's API.
  \item \textit{Execution}: the program runs and assigns the built model to a module-level variable.
  \item \textit{Validation}: the building has at least one storey, part names are unique, every joint connects existing parts, and every movable joint has both min and max limits.
  \item \textit{Connectivity}: every part is joined to the building's root, no part stands clear of the built plan at its own height, and every movable joint has a non-zero range.
  \item \textit{Tests}: \texttt{run\_tests()} passes, and each fact that the agent declared before coding, a count such as the number of storeys or the presence of an element, holds on the built model, independently of the agent's own tests.
  \item \textit{Export}: the model is successfully exported as URDF with OBJ meshes, which also checks that every part can be written out.
\end{enumerate}
Alongside these steps, the compiler runs the quality checks of the verifier below, which only add warnings. It returns one text block with the status, a one-line summary, metrics such as the numbers of storeys, parts and joints, the errors, the warnings and, when the program raised an exception, its traceback; a compile of unchanged code returns the previous block without running again.

\boldparagraph{Geometry kernel}
In this work we explicitly require to not use heavy third-party 3D modeling software in code itself, such as Blender or a CAD kernel. To represent geometry, we limit the agents to use three lightweight Python libraries, \texttt{trimesh}, \texttt{manifold3d} and \texttt{shapely}, together with \texttt{numpy}, so that geometry is built headless inside each compile and the buildings of a district can compile in parallel. Blender is used only to render the model. On top of these libraries, we provide a fixed list of primitives and operations in our SDK's geometry kernel, most of them are inspired from Blender's list of mesh primitives and operation:
\begin{itemize}
  \item \textit{Solid primitives}: box, cylinder, icosphere, UV sphere, cone, frustum, pyramid, capsule, torus and dome.
  \item \textit{Flat primitives}: plane, grid and disc, and a raw mesh from given vertices and faces.
  \item \textit{Transforms}: translation, scaling, rotation, merging and cloning.
  \item \textit{Booleans}: union, difference and intersection.
  \item \textit{2D profiles}: rectangle, rounded rectangle, super ellipse, regular polygon, star, circle and arc.
  \item \textit{Moldings}: trim cross-sections composed from the classical elements fillet, corona, ovolo, cavetto, cyma recta, cyma reversa and bead, or taken from presets such as the ogee.
  \item \textit{Paths}: helices, Catmull-Rom splines and B\'ezier curves;
  \item \textit{Generators}: extrusion, revolution, loft, sweep, molding sweep around an outline, screw, and tubes along a spline or a poly line.
  \item \textit{Mesh modifiers}: array, radial array, mirror, symmetrize, solidify, offset surface, subdivision, smoothing, decimation, weld, wire frame, convex hull and plane cut.
  \item \textit{Deformations}: twist, bend, taper, stretch, shear and displacement.
\end{itemize}

\boldparagraph{Verifier}
Each compile returns three aspects: errors, quality warnings and renders. 
\begin{itemize}
    \item \textit{Quality warnings}: floating parts, joints with colliding parts when moved, inconsistency with the evidence data.
    \item \textit{Errors}:
    the errors from compiling code process.
    \item \textit{Renders}: after each fresh clean compile with no errors, the model is rendered from the resolved pose of every reference photo, and the agent compares them to give the feedback.
\end{itemize}

\subsection{Building Process in Our Harness}
\label{supp:process}

\boldparagraph{Plan}
When all the multi-modal evidence is given and the coarse specification is defined, before writing the code, the builder agent is asked to write a plan following a template structure, to use language to describe its task. Empirically we find it's better to prompt the agent in this way, \eg for not missing details in the reference images. When a skill library is present, the plan follows a skill search and names what will be called or why not, and before the run may conclude, the harness compares the promised skills with the script once and asks for the gap to be closed or explained, and the answer will also be updated in the plan.

\boldparagraph{Turns}
As in Articraft~\cite{zhou2026articraft}, the builder works in turns, and one turn is one agent call: the agent reads the conversation so far and answers with text and tool calls, and the harness runs every call in order and appends its result. 

Several tool calls in one answer form a single turn, and the messages that the harness adds after them, such as the renders after a fresh clean compile, are not turns. The tools read and edit the program, compile it, probe the compiled model, declare the facts to test, submit the plan, and search skills or the web, so planning also happens within these turns, and the program cannot be written before a plan exists. 

A turn that edits the program without compiling it is reminded to compile in the same turn, since the compile would otherwise cost a turn of its own. No tool finishes a run: the model concludes by answering with text alone, which the harness accepts only when the facts are declared, the plan is submitted and the latest program has compiled without errors; a few checks, such as a failed massing or skills that the plan promised but the program does not call, can send it back a bounded number of times. We cap the builder at $100$ turns, and most runs conclude well before the cap. A run that reaches it, or an optional cost cap, keeps the last program that compiled without errors as the final output. These turns are those of the API version; in the CLI version, the coding agent's own harness runs the defined loop, details are in Sec.~\ref{supp:instantiations}.

Every run records its compile failures, tool errors, and retries throughout the turns. The harness evolving stage will read these records.

\subsection{Visual Refinement Stage}
\label{supp:refine}

As stated in main paper, we define an optional visual refinement stage to focus on local details to further improve the building quality. It contains three independent agents: a critic to detect initial defects, a coder to update the code, and a judge to decide if the updates should be kept.

\boldparagraph{Critic}
The critic renders the finished building from wide and close-up views and freezes a list of defects once, each with a target crop cut from the original reference images. We explicitly prompt the critic to focus more the geometry and shape level defects in this step.

\boldparagraph{Coder}
One persistent coder agent takes the defects one at a time and writes, for each, a function that \texttt{building.py} calls. Every new function is tested on its own~(build, call, validate, joint clearance, export, render) and won't be used if this function gets a broken compile.

\begin{figure}[t]
  \centering
  \includegraphics[width=\linewidth]{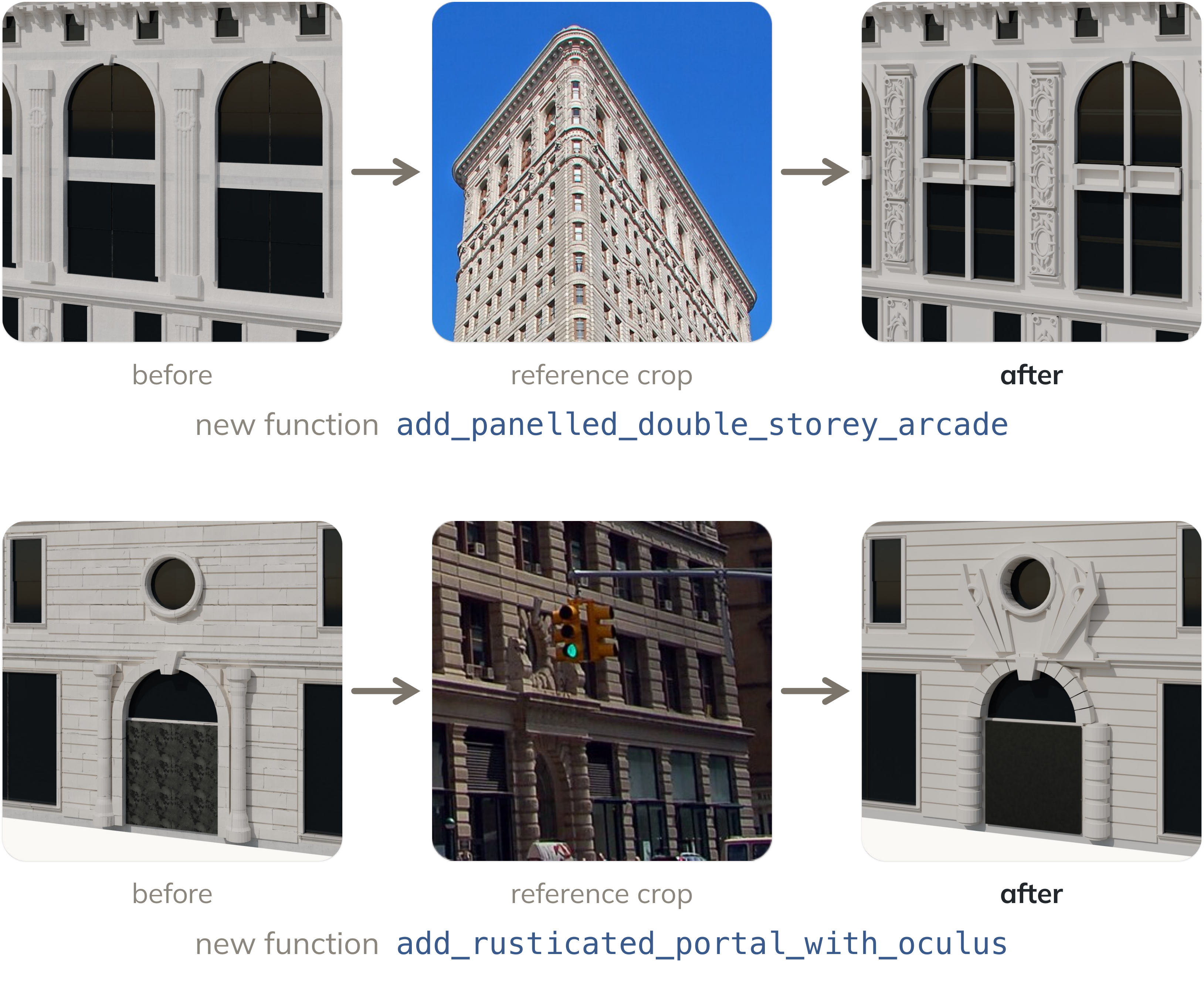}
  \caption{\textbf{Visual refinement.} We show two parts of one building before~(left) and after~(right) the visual refinement stage.}
  \label{fig:supp_refine}
\end{figure}

\boldparagraph{Judge}
Each round, a fresh judge with no memory of earlier rounds rates every frozen defect as solved, improved, or unsolved. The loop runs while any defect is unsolved, within a round budget. The functions stay with the run, where harness evolving reads them. Fig.~\ref{fig:supp_refine} shows two defects in the Flatiron building before and after the visual refinement stage.

\subsection{Two Instantiations}
\label{supp:instantiations}

Our harness has two instantiations, which differ only in who runs the agent loop within a stage. In both, a Python orchestrator owns every deterministic step of a building: it prepares the inputs, runs the stages in order~(inputs, builder and the optional refinement), checks the existences of the result for each stage before the next one starts, tracks the cost and writes the run records. Both use the same SDK, compiler, verifier and renderers, so that their runs are comparable.

\boldparagraph{API version}
Our own agent loop calls the LLM through its official API in the turns as mentioned in Sec.~\ref{supp:process}. It holds the conversation, offers a fixed set of tools and runs every call itself. The tools are also the agent's boundary: it has no shell, reads only its program and the SDK documentation, and reaches the web only through corresponding tools. \textbf{All} our runs with Gemini 3.8 Flash use this version, including \emph{base}, \emph{evolve} and the city-scale runs.

\boldparagraph{CLI version}
Each stage is one task to an existing coding agent's own harness, such as Codex~\cite{OpenAI2026Codex}, run headless, which keeps its own loop and its own tools. Unlike the plain coding agent baseline \emph{Codex$^*$}, which starts from the street addresses alone, the agent here works \textit{inside} our harness: its tasks follow our stages, from grounding the evidence and the specification to building and refining, each with our standing rules and a prompt for the stage, and our SDK, compiler, verifier and renderers are available as commands in its workspace. Since the harness cannot steer the agent during a task, the top-level orchestrator checks the result instead: after each task, a file contract checks the stage's output with the same functions as the API version, such as a program that compiles without errors and a complete plan. In the refinement task, the agent writes the defects and the repairs itself and runs the judge of each round as a fresh sub-agent, with the same rounds as the API version. The agent runs in a sandbox that shows only its run folder and, read-only, our code and the run's skill library. \emph{Strong} uses this version with GPT-6 Astra in Codex.

\subsection{Harness Evolving}
\label{supp:evolve}

Harness evolving~(Sec.~\ref{sec:evolve}) is done through the CLI, as one task to a coding agent over the pairs of strong and base runs on $\mathcal{R}_{\text{evo}}$. As for a stage of a building, the orchestrator prepares the task and checks the result with a few requirements: every candidate function needs to be folded into a skill or declined for a reason, every skill should its acceptance gates, and nothing outside the folder of the evolved harness has changed. This requirements enforces the two rules of Sec.~\ref{sec:evolve}, that every candidate is accounted for and that no skill is accepted on the agent's own judgment. The task can run with either Claude Code or Codex, and we made sure that the harness behaves consistently across the two: both receive the same instructions and command-line tools and must meet the same contract. In this work, we run harness evolving with GPT-6 Astra in Codex.

\begin{figure*}[t]
  \centering
  \includegraphics[width=\linewidth]{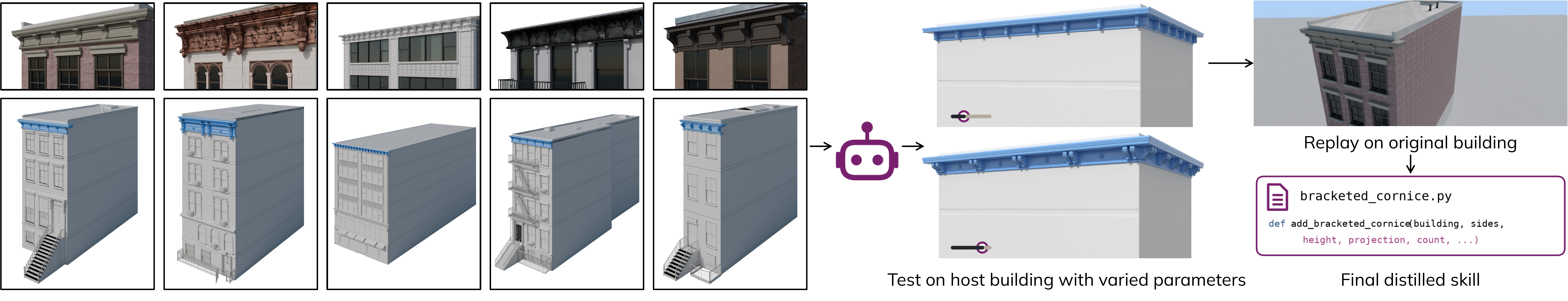}
  \caption{\textbf{From candidates to a skill.} Different versions of cornices from several strong runs are merged into one parameterized skill, which enters the library only after three acceptance gates.}
  \label{fig:supp_evolve}
\end{figure*}

\boldparagraph{Pre-pass}
Before the task, the pre-pass step, with no agent calls, collects the candidate functions. The pool $\mathcal{F}_{\text{cand}}$ of Eq.~\ref{eq:cand_pool} holds the top-level functions of each strong run's program, grouped across buildings by name. The paired run traces are, for each pair, a collection with the reference photos and the final renders of base and strong and the records of both runs~(Sec.~\ref{supp:process}). These data can show which structures base failed to build on the same building.

\boldparagraph{Skills}
A skill $g_k(\theta)$ is essentially one Python file built around one entry function: an $L_4$ skill \texttt{add\_<structure>(building, ...)} builds and places all of its parts, keeping the part hierarchy and its rules inside, and an $L_5$ skill \texttt{shape\_(...)} returns the geometry of it. Its parameters $\theta$ are the photo-observable numbers of the structure, such as repetition counts and sizes in storey and bay units, and can never be world coordinates. 

For cross-building merging, the instructions ask the agent to merge the versions of one structure from different buildings into one skill whose parameters rebuild each version. A candidate that is not folded into a skill is declined for one of four reasons: (1)~not a valid element, \eg a helper or a test; (2)~a function belong to $L_3$ level; (3)~repeats with one existing SDK call; (4) not being actually used or borken. Fig.~\ref{fig:supp_evolve} illustrates the path of one structure from its candidates to an accepted skill.

\boldparagraph{Acceptance gates}
Of the three gates of Sec.~\ref{sec:evolve}, the function test calls the skill on one fixed synthetic host building, which is with a bare four-storey massing, so that everything on it is the skill's own geometry. The form check reads the code before it runs: the skill must use every shape argument that it writes inside and may not call SDK internals. It also rejects fixed values in the function parameters, so the builder must then  read from its own evidence to pass each value. The replay check swaps the skill into a copy of a strong program it merges from, compiles the copy, and renders it next to the original from the same view.

\boldparagraph{SDK and checks}
Besides the skill library $\mathcal{L}^*$, we also allow the agent to edit a copy of the SDK, which only the evolved harness imports, and to add checks to the verifier. An SDK edit is kept only when the SDK's own tests pass and the programs of every pair still compile. Together, the library, the SDK copy and the checks form the package that the main paper appends to the base harness. In practice, however, the agent makes only a few SDK edits and adds only a few checks, and these changes are neither consistent across calls nor of clear benefit, whereas the distilled skills are directly useful and informative. The main paper therefore presents harness evolving through its skills.

\subsection{Roads and Street Furniture}
\label{supp:streets}

\begin{figure*}[t]
  \centering
  \includegraphics[width=\linewidth]{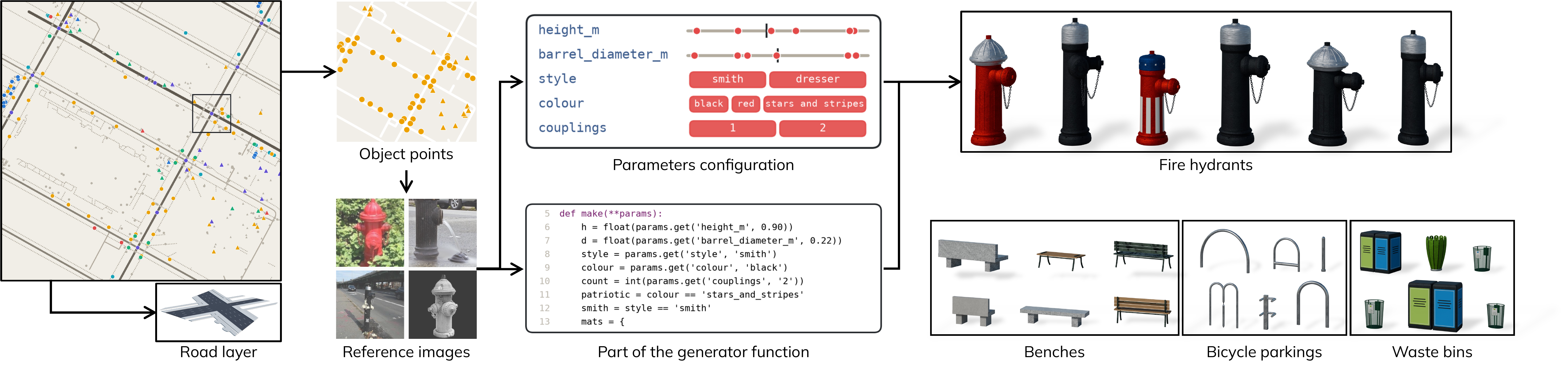}
  \caption{\textbf{Street layers.} The road layer turns mapped roads into ground slabs~(bottom left), and the street-furniture layer writes one parametric program per category and one instance is sampled for every mapped object~(right). Here we show the process for the fire hydrant category and its six sampled instances, along with other sampled instances on the bench, bicycle parking, and waste bin categories.}
  \label{fig:supp_street_layers}
\end{figure*}

To assemble a complete district, the main paper combines the reconstructed buildings with two street-level layers, one for the roads and one for the street furniture. Like the buildings, both layers are represented as code and built from map locations, in the same coordinate frame as the buildings, so that the three layers compose into one scene~(Fig.~\ref{fig:supp_street_layers}).

\boldparagraph{Road layer}
The road layer is a deterministic program that uses no LLM. It reads the mapped roads of the district with their tags, and gives each road class an editable cross-section profile: whether it is a carriageway or a pedestrian surface, its number of lanes or its width, and whether it has kerbs, sidewalks and lane markings. The width of a road follows its own width tag when one is mapped, then its number of lanes, then its class. The carriageway is the union of all roads, so that junctions merge; kerbs and sidewalks are rings offset around it, footways and pedestrian streets become paths of their own, and dashed markings divide the lanes and stop short of the junctions. All parts are ground slabs in asphalt, concrete or paint, with the sidewalks at the ground level of the buildings and the carriageway one kerb height below.

\boldparagraph{Street-furniture layer}
The street-furniture layer covers the discrete objects along the streets, such as traffic signals, street lamps, bus stops, benches and fire hydrants. Without any agent call, we first collect the district's objects in the map, from map nodes and ways with their tags and from objects detected in street imagery, and groups them by tag. A categorizing agent sorts this large number of groups into less than $100$ categories, and leaves out what is not a street object. For each category, a builder agent then writes one parametric program with the same geometry kernel of the buildings~(Sec.~\ref{supp:sdk}). This is a relatively simple agent harness comparing to the main paper: it has no hierarchy and no refinement stage, and the builder searches the web for references and checks each compile on its own renders of the default build and of several parameter settings. The important thing is the agent here needs to write a parametric function to try to cover all styles in the searched references. The parameters can be string and float values. Every mapped object then becomes an instance of its category's program at its mapped position. Fig.~\ref{fig:supp_street_objects} shows visualizations of example objects.

\section{Additional Experimental Details}
\label{supp:exp}

\subsection{Experimental Setup}
\label{supp:setup}

\boldparagraph{District and sets}
The district is a \planAreaKm{}\,km$^2$ part of Midtown Manhattan with \nPlanBuildings{} buildings in
OpenStreetMap, and the city-scale runs attempt every one of them. Set A has \nSetA{} buildings, and the strong and base pairs and harness evolving come from
it. Set B has the other non-overlapping \nSetB{} buildings as the held-out set. Both sets are chosen to cover many different building styles. 

For 3D IoU computation, the ground truth is the NYC 3-D Building Model~\cite{barbosa2014structured}, a CityGML model captured from aerial photogrammetry in 2014, at level of detail~(LOD) 1.5, and LOD2 for some landmarks. So this data can serve as a "coarse" geometry GT. Buildings that it does not contain are left out for evaluation of every method. It's also required in all evaluated methods the agent \textbf{can not} access this data source.

\boldparagraph{Configurations}
\textit{Strong} is GPT-6 Astra in Codex, run in the CLI version of our harness (Sec.~\ref{supp:instantiations}) with the builder and the refinement stage, at high reasoning effort. \textit{Base} is Gemini 3.8 Flash with high thinking in the API version without refinement stage. \textit{Evolve} is base with the harness of one evolving call by Codex on the \evoPairs{} Set A pairs. We also use a second pair to further prove the validness of the evolving. For the second pair, both \textit{base} and \textit{strong} are Gemini 3.8 Flash, with medium and high thinking respectively. The results are in Tab.~\ref{tab:pair2}.

\boldparagraph{Codex$^*$}
Codex$^*$ is Codex with GPT-6 Astra working alone, in a sandbox that shows none of our code or data. It is
given the street addresses, web access and \texttt{numpy}, \texttt{trimesh} and \texttt{shapely}, and is
asked for the same output format (URDF and meshes). It may not download the ground truth or any other 3D data, which we
audit in its logs. It runs in calls of five buildings, with the reasoning effort of strong and a budget
close to strong's mean cost per building, and is asked to use the budget fully. Since it places each
building itself, we move each of its models onto the ground-truth footprint centre before evaluation, so that IoU
measures its modelling without its placement error.

\boldparagraph{City-scale ablations}
The ablations run base's model and settings on the whole district and differ from base in one switch
each. Without grounding, the builder has no street or aerial images, no web research (identity, cited
facts, city records), no web tools and no materials read from references; it keeps the map's footprint,
tags and building parts. Without feedback, a compile returns pass or fail and the errors only: no rendered
views reach the builder, the massing check is off, failures of the placement checks and of the check on
the plan's declared elements are hidden, and the tool that probes the model is removed.

\subsection{Evaluation Metrics}
\label{supp:metrics}

\boldparagraph{IoU}
For 3D volume IoU, we compare roof-height maps of the model and of the ground truth on a 0.5\,m grid,
clipped to the building's lot; 2D footprint IoU compares their outlines. Both are computed per building, and a table
averages them over the buildings that all its methods finished.

\boldparagraph{Shape diversity per building}
Shape diversity measures how varied a model's geometry is, with no ground truth. Following Fig.~\ref{fig:supp_diversity} (top), we can split the exported 3D model of a building~$b$ into its parts $\mathcal{P}_b$, the connected pieces of its mesh, and define each part $P$ by its three sides $\bsigma(P) = [\sigma_x, \sigma_y, \sigma_z]$, measured along the part's own principal axes from the longest to the shortest, which do not depend on its position or orientation. Rounding each side to a multiple of $\delta = 0.2$\,m gives the part's shape definition
\begin{equation}
  s(P) = \bigl[\lfloor \sigma_x / \delta \rceil,\, \lfloor \sigma_y / \delta \rceil,\, \lfloor \sigma_z / \delta \rceil\bigr],
  \label{eq:div_shape}
\end{equation}
so all copies of an element, such as the window sills of a facade, share one shape. The building's part distribution is the share of its parts in each shape,
\begin{equation}
  p_b(s) = \frac{\bigl|\{P \in \mathcal{P}_b : s(P) = s\}\bigr|}{|\mathcal{P}_b|},
  \label{eq:div_dist}
\end{equation}
and its shape diversity is the exponential of the Shannon entropy $H$ of this distribution,
\begin{equation}
  D_b = \exp H(p_b) = \exp\Bigl(-\sum_{s} p_b(s) \log p_b(s)\Bigr).
  \label{eq:div_bldg}
\end{equation}
This is essentially the effective number of distinct part shapes: $n$ equally common shapes score $n$, and a few shapes repeated in large numbers will lower the score. The \emph{bldg.} column of the tables reports the mean of $D_b$ over the buildings of a set.

\boldparagraph{Set shape diversity}
A set of $N$ buildings has its own part distribution, which pools those of its buildings with equal weights~(Fig.~\ref{fig:supp_diversity}, middle and bottom),
\begin{equation}
  \bar p(s) = \frac{1}{N} \sum_{b=1}^{N} p_b(s),
  \label{eq:div_pool}
\end{equation}
and its set shape diversity is the effective number of distinct part shapes in the whole set~\cite{jost2007partitioning},
\begin{equation}
  \gamma = \exp H(\bar p).
  \label{eq:div_set}
\end{equation}
The \emph{set} column of the tables reports this value $\gamma$. A shape that several buildings use counts once for the set, so different sets can have very different distributions. In Fig.~\ref{fig:supp_diversity}, the three buildings of Set~X share their most common shapes, and their pooled distribution stays concentrated on them, while in Set~Y the loft and the stone front bring shapes of their own, and the pooled distribution spreads over many more.

\begin{figure}[t]
  \centering
  \includegraphics[width=\linewidth]{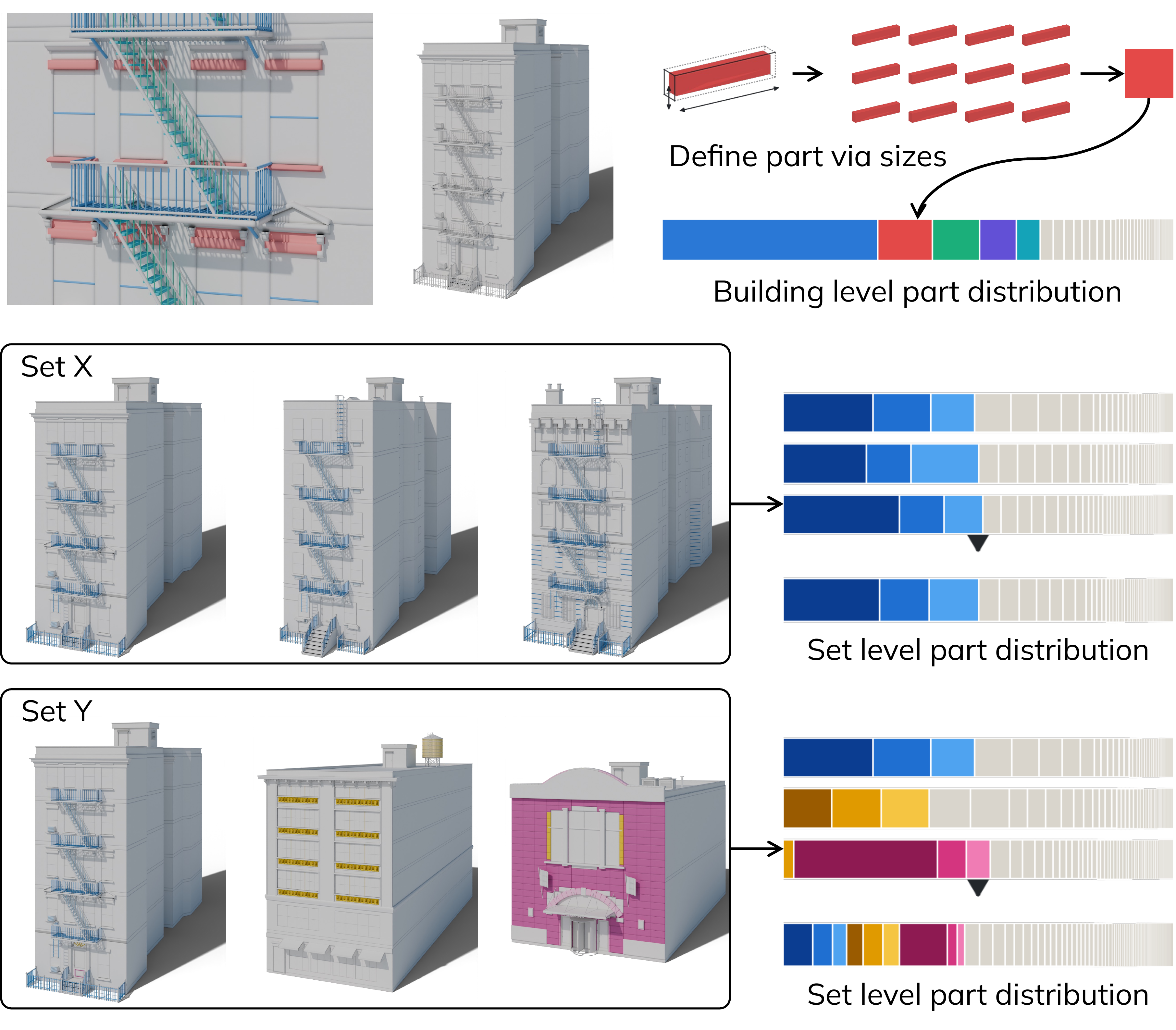}
  \caption{\textbf{Shape diversity of a building and of a set.} Top: a part is a connected piece of the model's mesh, defined by its three sides. The building's part distribution is the share of its parts in each shape~(color: the most common shapes, grey: the rest). Middle and bottom: a set's part distribution pools those of its buildings with equal weights. The three walk-ups of Set~X use the same few shapes, so their pooled distribution stays concentrated. Set~Y adds a loft and a stone front with shapes of their own, so its pooled distribution spreads over many more shapes and its set shape diversity $\gamma$ will be much higher.}
  \label{fig:supp_diversity}
\end{figure}

\boldparagraph{Why shape diversity}
The ground truth of IoU holds only the coarse massing, which our harness can fix mostly in the specification before any code is written. What the agent writes on top of it, the facade systems, the architectural elements and their shapes, is invisible to IoU, and this geometric expressiveness is what shape diversity measures. It reads the exported geometry alone, which is deterministic and scores every method in the same way, \emph{Codex$^*$} included. 

It counts kinds of parts rather than amounts: neither a facade tiled with thousands of identical bricks nor a model made of a few repeated primitives scores high, while distinct cornices and window surrounds do. The set level metric further adds what no average over buildings can see. Evolved skills are reused across the whole district, and a library that put the same elements on every building would raise each building's score while the district stays uniform. For buildings of a given diversity, $\gamma$ ranges from that diversity, when all buildings use shapes alike, to $N$ times it, when no two share a shape, so it tells such sets apart, as Sets~X and~Y show.



\boldparagraph{VLM rank}
For each building, one call to a VLM~(Gemini 3.8 Flash) shows the reference photos of the building, and three fixed view renders (512\,px) of $N$ method's final models, in shuffled order, and asks for a ranking of the methods on realism, fidelity to the reference photos and detail, from 1~(best) to $N$~(worst). Each table ranks exactly its own methods. On Sets A and B, each ranking is judged five times, in a new order each time, and we report the mean and standard deviation of the five mean ranks.

\boldparagraph{City-scale VLM}
In Tab.~\ref{tab:city}, a VLM ranks each run against base per building, and we report the share of buildings on which it ranks the run first. In Tab.~\ref{tab:ablation}, one joint ranking of base and the variants per building gives, for each variant, the
share of buildings on which base is ranked above it.

\boldparagraph{Cost}
Cost is reported in USD and tokens per building, with tokens as uncached input, cached input and output, in millions. For strong and Codex$^*$, it counts the main agent thread at the API rate. We follow the common settings~\cite{shen20264dcodebench} to report a final aggregated number for token usage.

\section{Additional Results}
\label{supp:results}

\begin{figure*}[t]
  \centering
  \includegraphics[width=\linewidth]{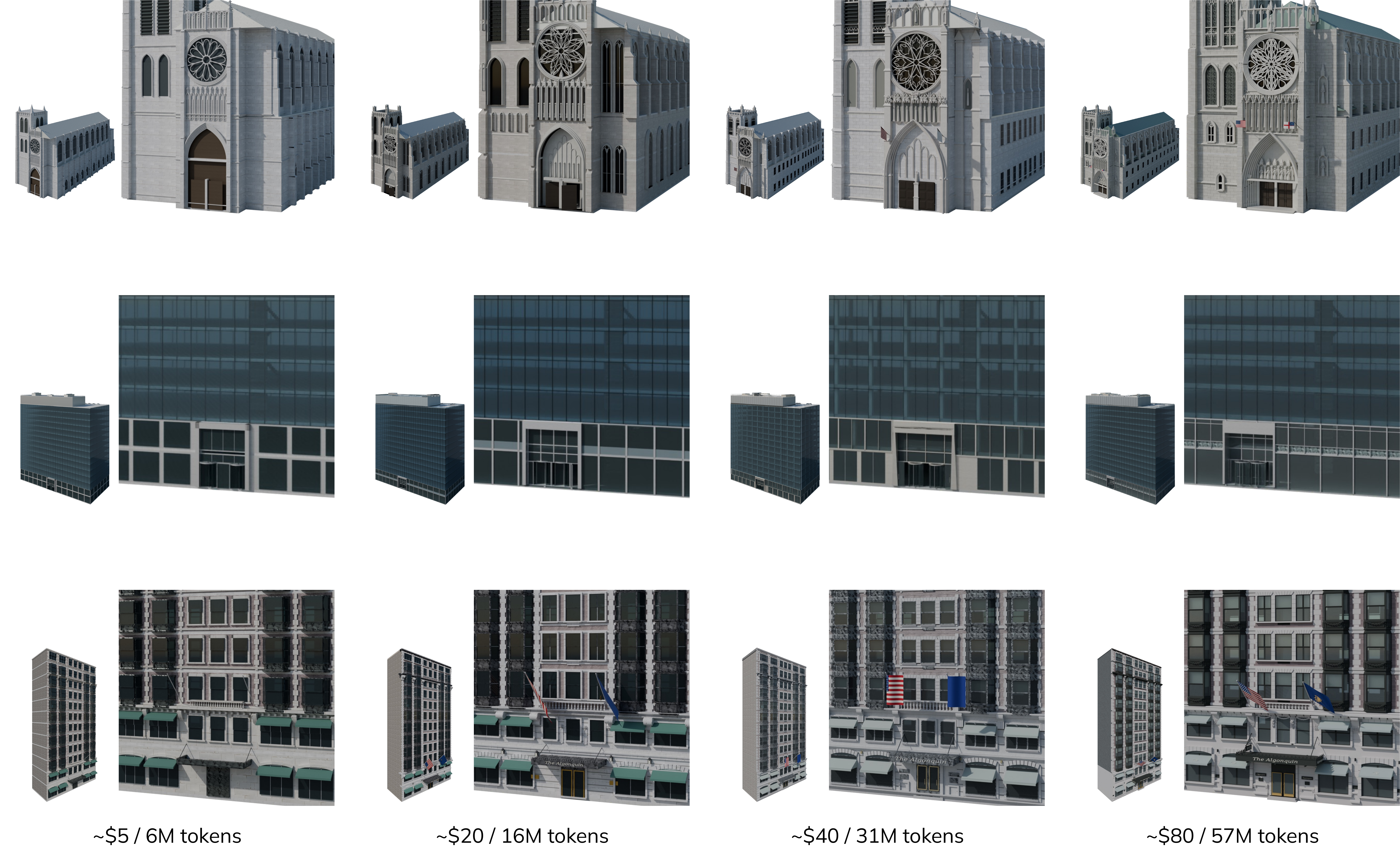}
  \caption{\textbf{Reconstruction at increasing budgets.} Each row is one building reconstructed with our \emph{strong} setting at four budgets per building, increasing from left to right; each cell shows the whole building and a close-up. Below each column: the budget for building and refinement, and the tokens per building, which include the grounding stage shared by all budgets.}
  \label{fig:supp_ladder}
\end{figure*}

Fig.~\ref{fig:supp_ladder} reconstructs three New York City buildings of different styles with our \emph{strong} setting at increasing budgets per building. Each budget is a hard cap, and the agent is prompted to use all of it. It's obvious that the more the agent spends, the more detail it models. As coding agents grow stronger and spend more, their reconstructions keep improving, but a city multiplies this cost by thousands of buildings. The core theme of our paper is therefore twofold: a harness regularizes how the agent reconstructs each building properly, and harness evolving distills strong runs into skills, so that a low-cost agent reconstructs buildings efficiently at large scale.

\subsection{Harness Evolving Analysis}
\label{supp:evolve_results}

\begin{table}[t]
  \centering
  \scriptsize
  \setlength{\tabcolsep}{1.8pt}
  \resizebox{\linewidth}{!}{
\begin{tabular}{@{}l ccccccccc@{}}
\toprule
 & \multicolumn{2}{c}{IoU$\uparrow$} & \multicolumn{2}{c}{Shape div.$\uparrow$} & \multicolumn{3}{c}{VLM rank$\downarrow$} & \multicolumn{2}{c}{Cost} \\
\cmidrule(lr){2-3} \cmidrule(lr){4-5} \cmidrule(lr){6-8} \cmidrule(lr){9-10}
Method & 3D & 2D & bldg. & set & Real. & Fid. & Det. & \$ & Tok. \\
\midrule
base & 0.790 & 0.867 & 14.6 & 40.6 & 2.44$_{\pm.02}$ & 2.39$_{\pm.04}$ & 2.59$_{\pm.04}$ & 1.02 & 3.56 \\
evolve & \textbf{0.831} & \textbf{0.917} & 18.1 & 63.7 & 1.88$_{\pm.08}$ & 1.93$_{\pm.11}$ & 1.87$_{\pm.02}$ & 0.95 & 4.05 \\
strong & 0.801 & 0.885 & \textbf{21.5} & \textbf{77.5} & \textbf{1.68}$_{\pm.06}$ & \textbf{1.68}$_{\pm.09}$ & \textbf{1.55}$_{\pm.03}$ & 6.48 & 31.76 \\
\bottomrule
\end{tabular}
}
  \caption{A second pair, on Set A: one model at two reasoning levels.}
  \label{tab:pair2}
\end{table}

\boldparagraph{A second model pair}
Tab.~\ref{tab:pair2} repeats harness evolving with a second pair of configurations from one model family (Sec.~\ref{supp:setup}): Gemini 3.8 Flash with high reasoning and the refinement stage as \emph{strong}, and with medium reasoning and the builder only as \emph{base}. Similar to the main pair's results in Tab.~\ref{tab:main}, \emph{evolve} improves on \emph{base} in IoU, shape diversity and all three VLM criteria at a similar cost. Its IoU even exceeds that of \emph{strong}, and its shape diversity and VLM ranks move toward \emph{strong} at a fraction of \emph{strong}'s cost.

\begin{figure}[t]
  \centering
  \includegraphics[width=\linewidth]{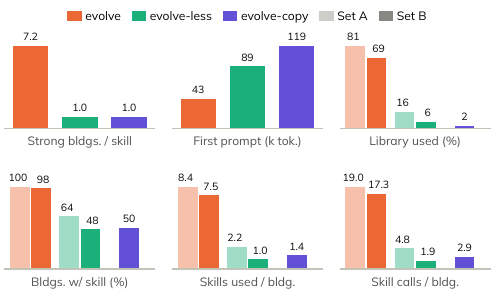}
  \caption{\textbf{Skill usage of each library.} Top, from left: strong-run buildings merged into each skill, the builder's first prompt (median over Set B), and the share of the library called at least once. Bottom: buildings that call a skill, skills used per building and skill calls per building. Light bars: Set A, where the skills were distilled; full bars: held-out Set B.}
  \label{fig:supp_usage}
\end{figure}

\boldparagraph{Skill usage}
Fig.~\ref{fig:supp_usage} shows how the base builder uses the three libraries of Tab.~\ref{tab:merge}. Each skill of \emph{evolve} merges several strong buildings, so its library is compact and the builder's first prompt is the shortest. The builder calls its skills on nearly every building and over most of the library, and this carries over to the held-out Set B. The libraries of \emph{evolve-less} and \emph{evolve-copy} are used much less: on Set B, about half of the buildings call none of their skills.

\begin{figure*}[t]
  \centering
  \includegraphics[width=\linewidth]{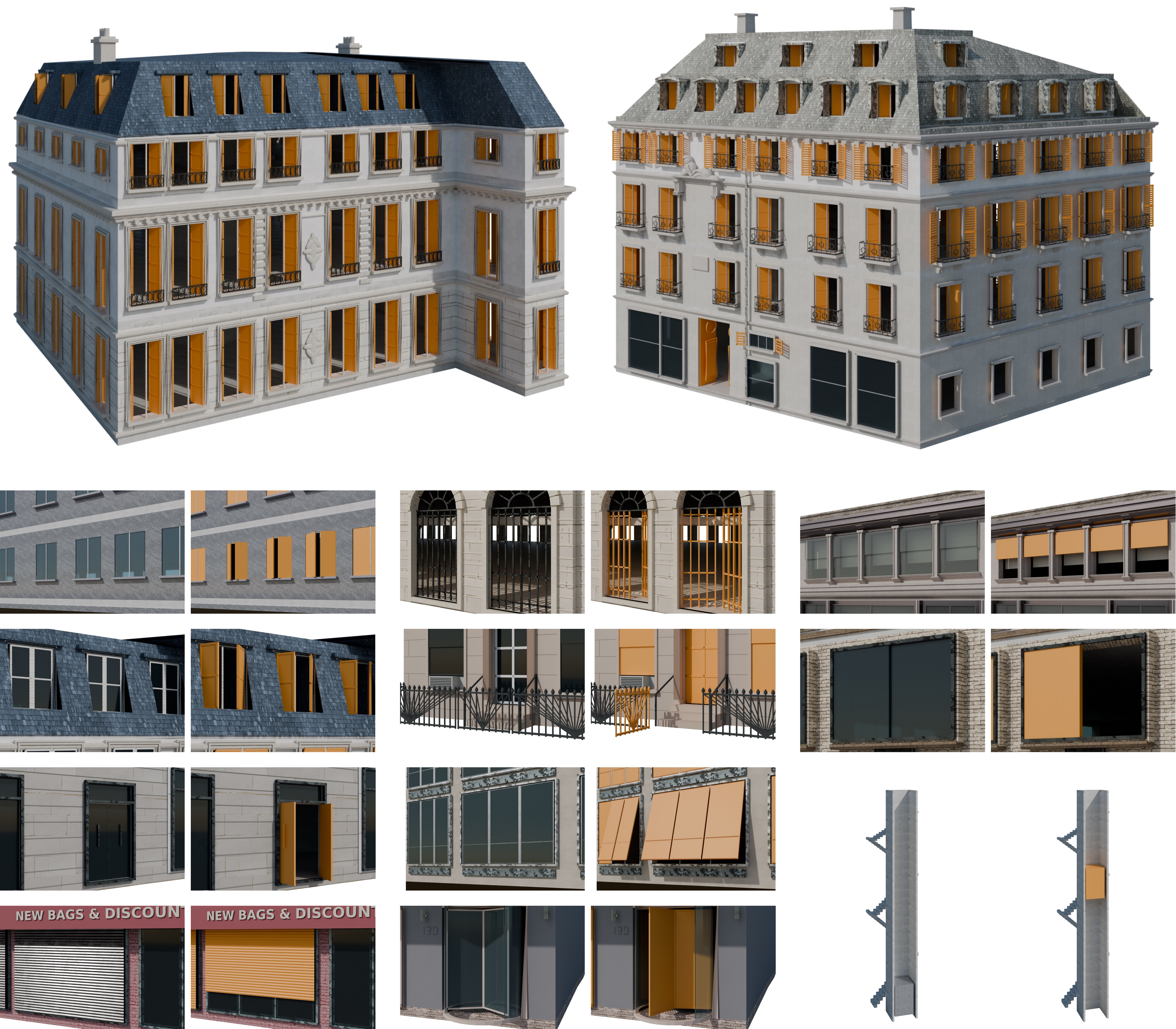}
  \caption{\textbf{Operable parts.} Top: two reconstructed buildings with all their operable parts shown in orange. Bottom: close-ups of pairs of articulation structure, each closed~(left) and opened~(right, highlighted in orange), such as hinged, top-hung and sliding windows, doors, gates, a roll-up shutter, a revolving door and the split view of an elevator well. These examples are taken from our method reconstructed buildings.}
  \label{fig:supp_artic}
\end{figure*}

\subsection{Properties of the Code Representation}
\label{supp:code}

Each reconstructed building is a program that builds named parts and joints, so it carries more than a textured surface. Here we qualitatively show three properties arising from this representation: operable parts, interior floors, and semantic and instance labels.

\boldparagraph{Operable parts}
\label{supp:articulation}
Fig.~\ref{fig:supp_artic} opens the moving parts of reconstructed buildings. Doors and windows turn on revolute joints or slide on prismatic joints, the agent also articulates parts such as gates, shutters and revolving doors, and the elevator well with the translational motion. Every joint moves within its limits, and each building is able to be exported in URDF format, that supports further operations.

\begin{figure*}[t]
  \centering
  \includegraphics[width=\linewidth]{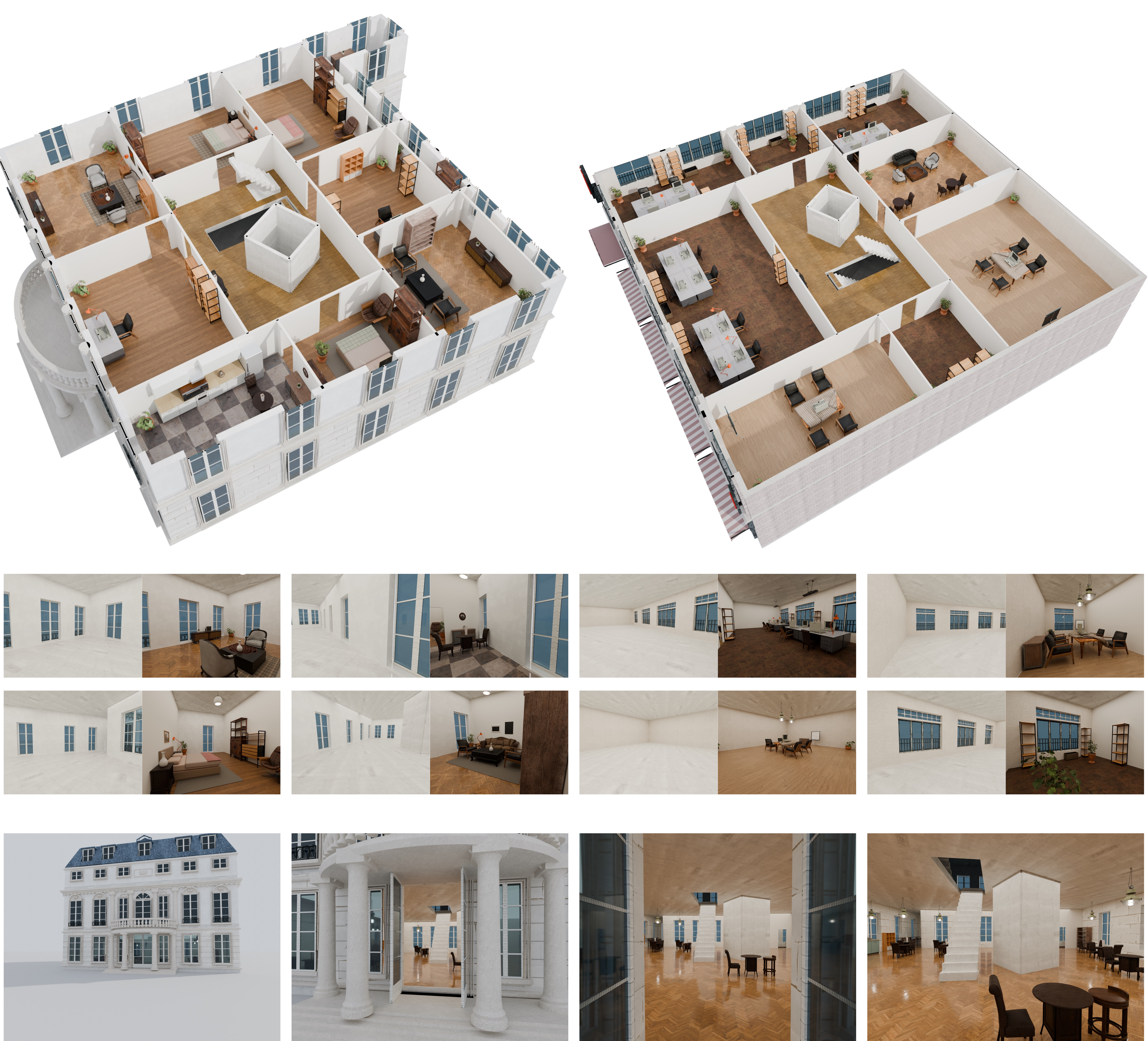}
  \caption{\textbf{Interior floors and indoor scenes.} Our reconstructions include basic interior structure like floors, ceilings, etc, which support generative interior decoration. These examples illustrate generations made by calling a coding agent~\cite{Anthropic2026Claude} to add furniture and room splits into our generated interior structure. Top: cut-aways of two reconstructed storeys, furnished as an apartment and an office. Middle: pairs of views of empty reconstructed storeys, each next to the same view with rooms and furniture added by a coding agent. Bottom: a camera walks from the outside through the opened doors into a furnished ground floor.}
  \label{fig:supp_indoor}
\end{figure*}

\boldparagraph{Interior floors}
\label{supp:indoor}
Each reconstructed storey is a hollow shell with a floor slab, walls with carved openings, operable doors and windows, and also stairs and elevator shafts to connect different storeys. In this work we focus only on building-level geometry, however this representation naturally supports downstream application like filling the empty space with indoor objects and room splits. Fig.~\ref{fig:supp_indoor} shows such capabilities: we ask a coding agent~\cite{Anthropic2026Claude} to  divide them into rooms and furnishes them with furniture models. Additionally on the bottom of Fig.~\ref{fig:supp_indoor}, a camera walks from the outside through the opened doors into a furnished ground floor, to show the potential for interior structures.

\begin{figure}[t]
  \centering
  \includegraphics[width=\linewidth]{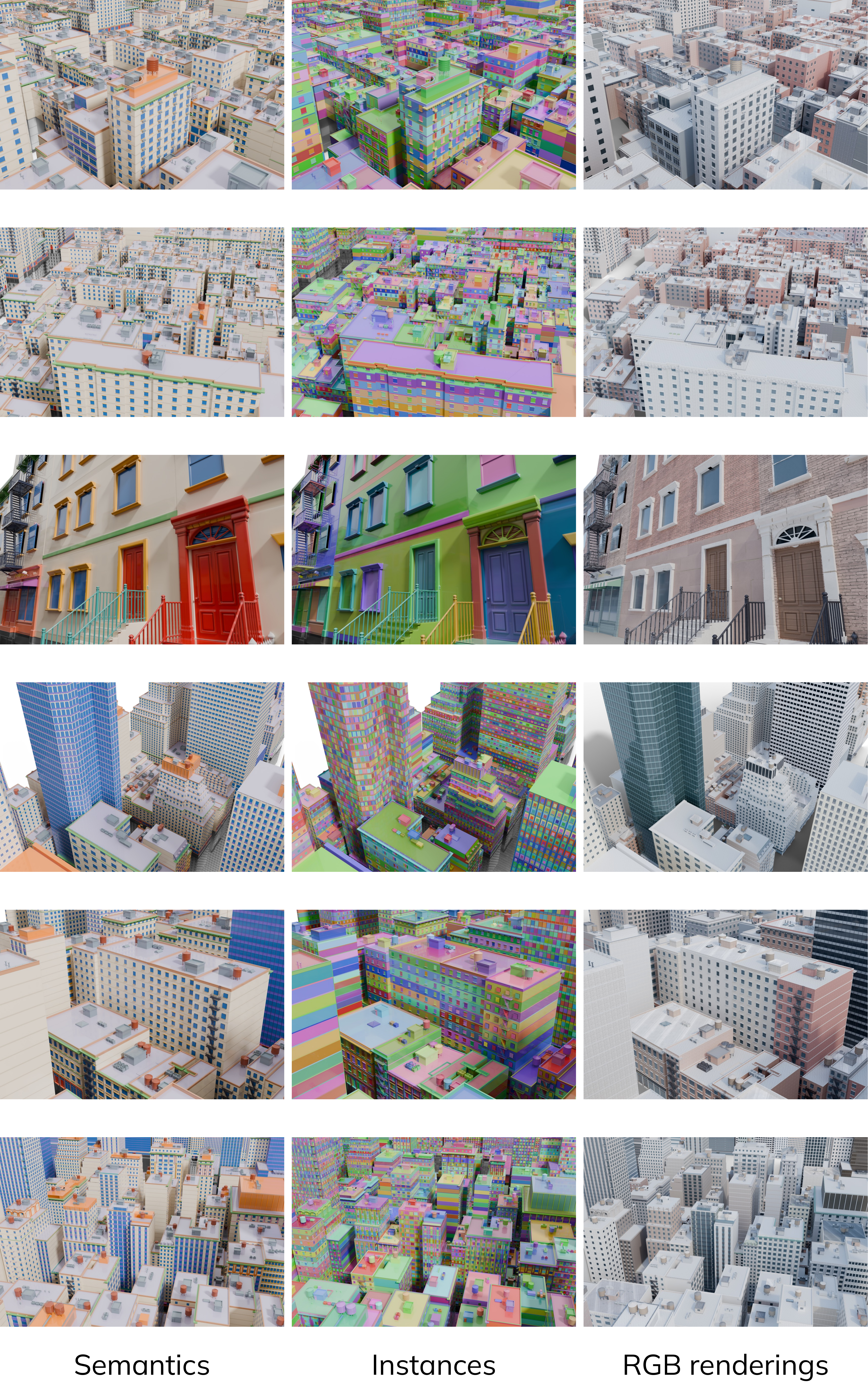}
  \caption{\textbf{Semantic and instance labels.} Six views of the reconstructed New York district, one per row: each part colored by its semantic class~(left) and by its instance~(middle), next to the RGB renderings~(right).}
  \label{fig:supp_semantic}
\end{figure}

\boldparagraph{Semantic and instance labels}
\label{supp:semantic}
Fig.~\ref{fig:supp_semantic} colors the reconstructed New York district of the main paper by semantic class and by instance. These semantic and instance representations also naturally emerge from the code. In the written code, the builder agent already names every part it writes, so a fixed list of name patterns assigns each part its class, and each URDF link, one named part, is one instance. These labels come with every reconstruction, with no segmentation model and no manual labeling needed.

\subsection{City-Scale Reconstruction}
\label{supp:city}

\begin{figure*}[t]
  \centering
  \includegraphics[width=\linewidth]{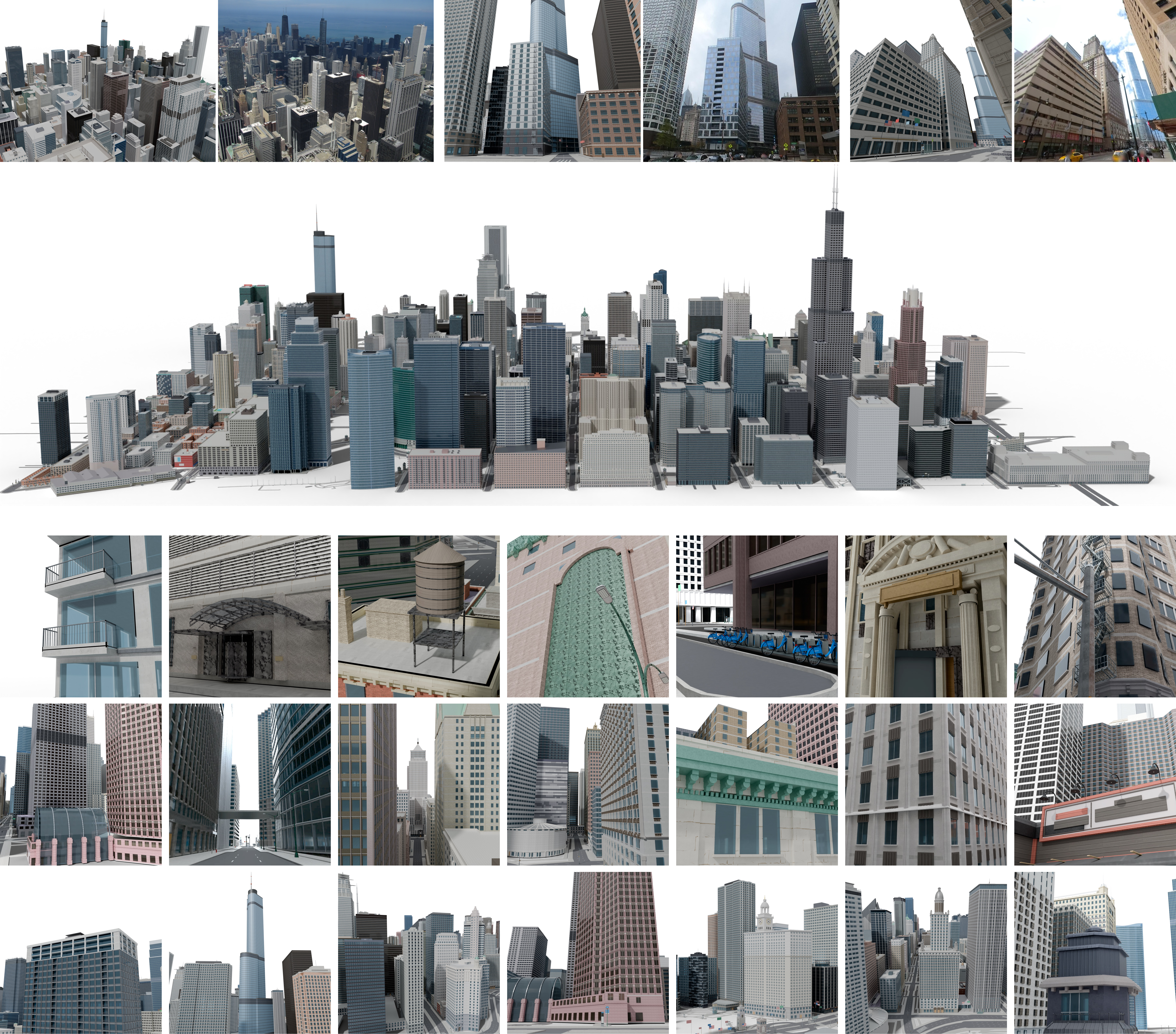}
  \caption{\textbf{Chicago.} The Loop and River North. Top: real photos next to renders of our reconstruction from the photos' viewpoints. Middle: the whole reconstructed region. Bottom: zoom-in views of local details.}
  \label{fig:supp_city_chicago}
\end{figure*}

\begin{figure*}[t]
  \centering
  \includegraphics[width=\linewidth]{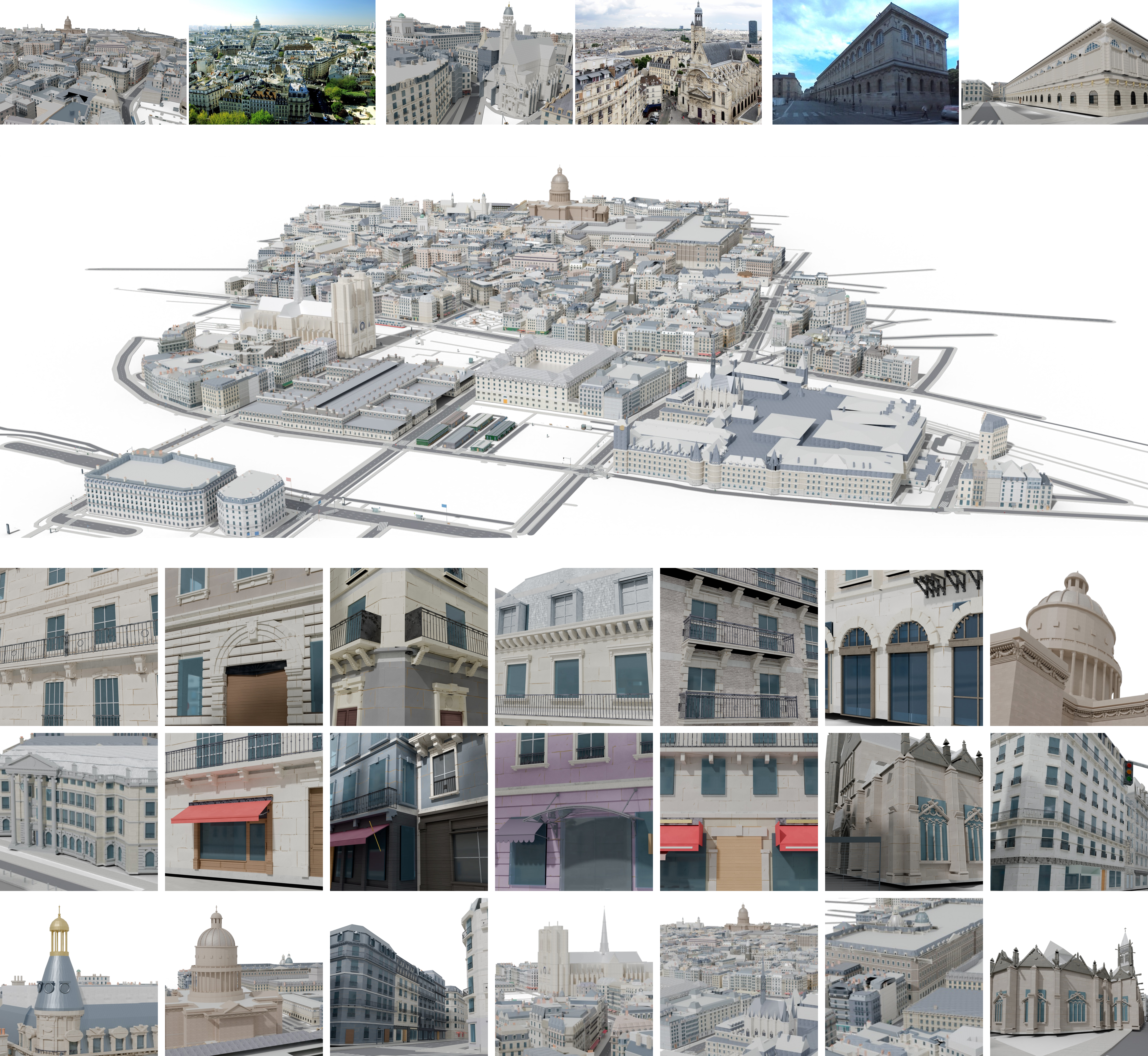}
  \caption{\textbf{Paris.} \^{I}le de la Cit\'e and the Latin Quarter. Top: real photos next to renders of our reconstruction from the photos' viewpoints. Middle: the whole reconstructed region. Bottom: zoom-in views of local details.}
  \label{fig:supp_city_paris}
\end{figure*}

\begin{figure*}[t]
  \centering
  \includegraphics[width=\linewidth]{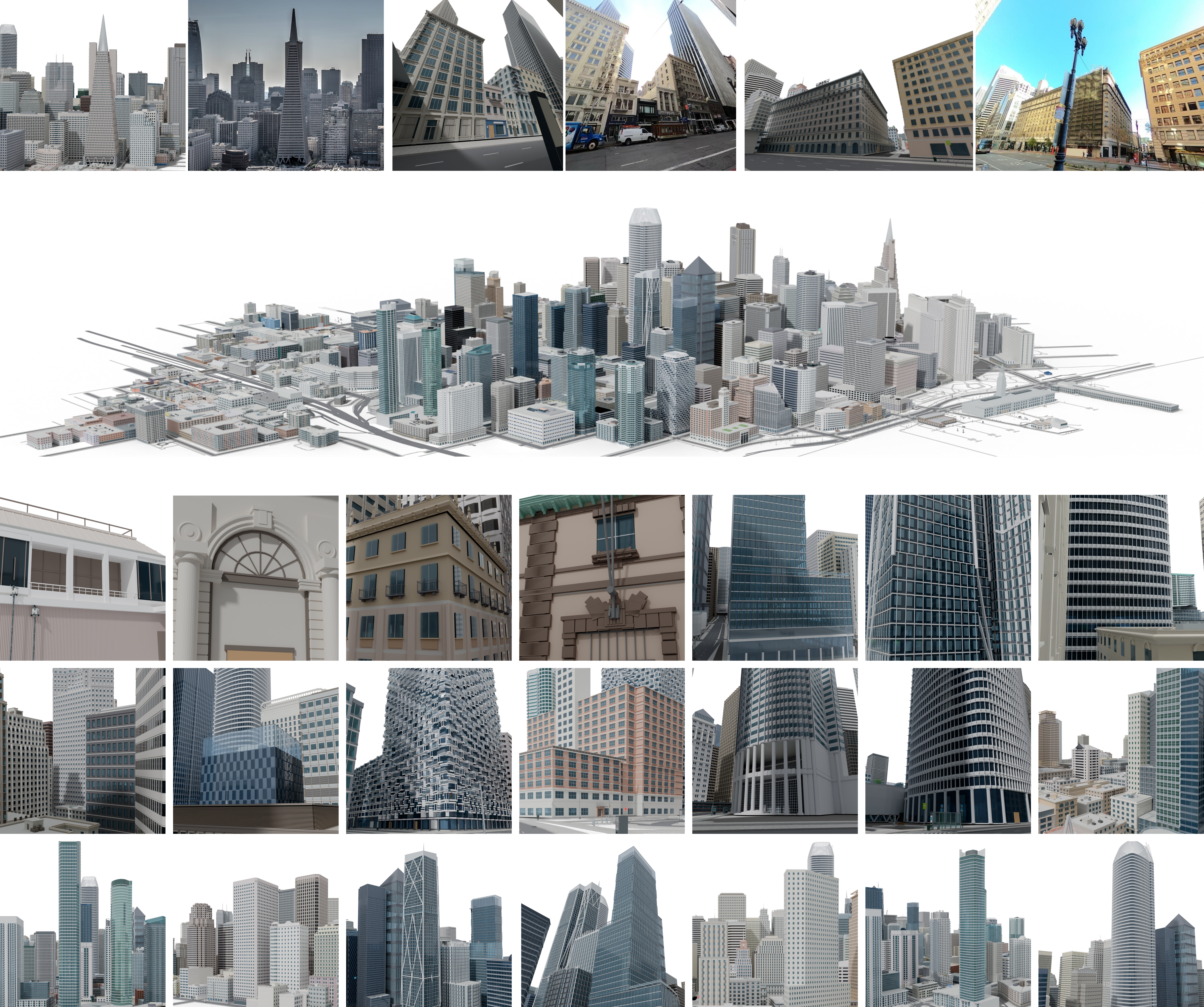}
  \caption{\textbf{San Francisco.} The Financial District. Top: real photos next to renders of our reconstruction from the photos' viewpoints. Middle: the whole reconstructed region. Bottom: zoom-in views of local details.}
  \label{fig:supp_city_sf}
\end{figure*}

Besides the Midtown Manhattan district of the main paper, we also reconstruct a dense region of each of three other cities: the Loop and River North in Chicago~(Fig.~\ref{fig:supp_city_chicago}), \^{I}le de la Cit\'e and the Latin Quarter in Paris~(Fig.~\ref{fig:supp_city_paris}), and the Financial District in San Francisco ~Fig.~\ref{fig:supp_city_sf}). Every building runs with Gemini 3.8 Flash at high reasoning, mainly to keep the cost of a whole region low. Each figure pairs real photos with renders of our reconstruction from the same viewpoints, shows the whole region, and zooms in on local details, showing that our pipeline can generalize to cities of different architectural styles.

\subsection{Street Objects}
\label{supp:objects}

\begin{figure*}[t]
  \centering
  \includegraphics[width=\linewidth]{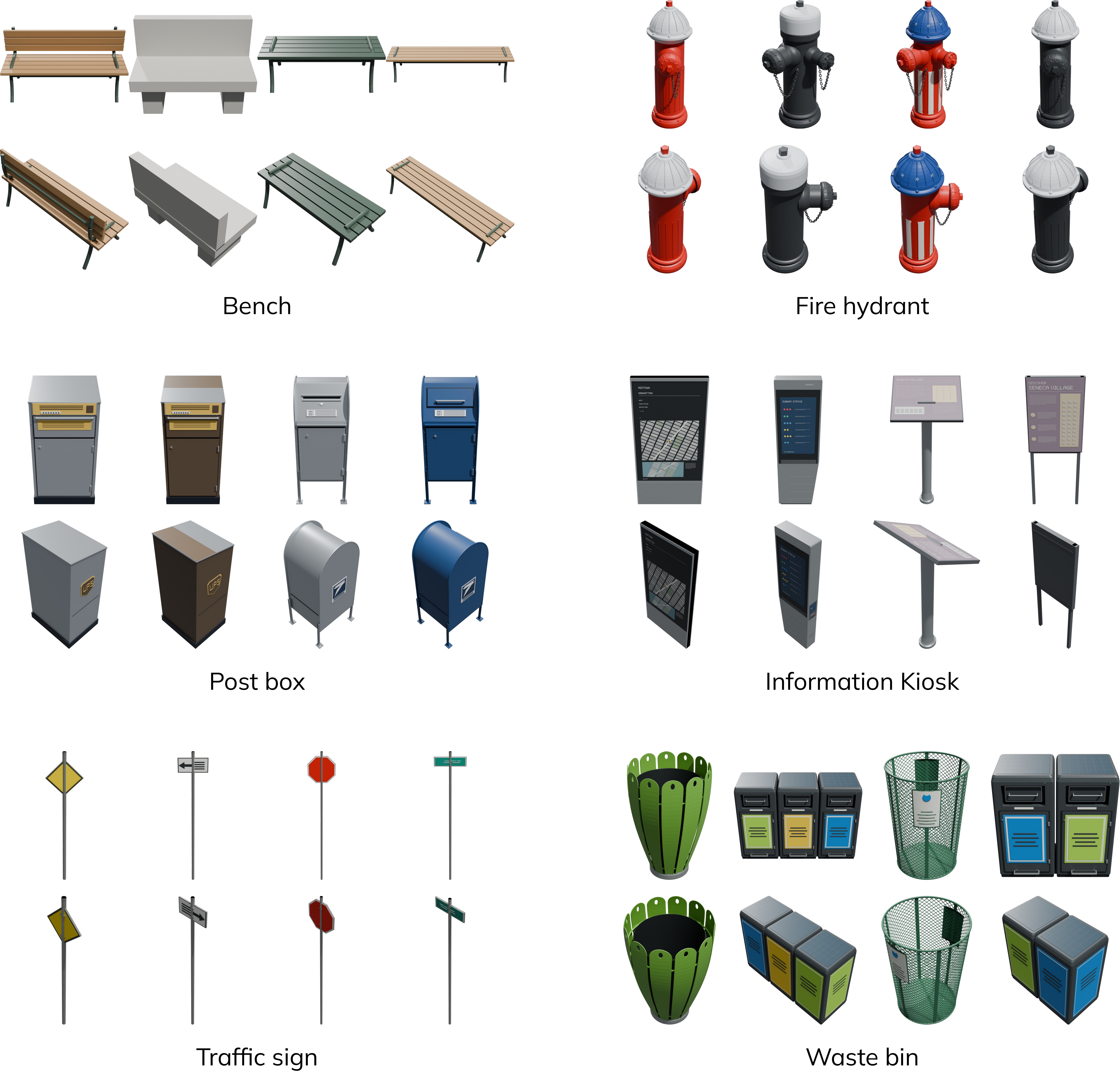}
  \caption{\textbf{Street objects.} Six categories of the street-furniture layer, each with four of its instances in the district, seen from the front (top row) and from behind at an angle (bottom row).}
  \label{fig:supp_street_objects}
\end{figure*}

Fig.~\ref{fig:supp_street_objects} shows six categories of the street-furniture layer of the Midtown district~(Sec.~\ref{supp:streets}). Each category is one parametric program written by its builder agent, and each instance is an object placed in the district, so one program covers the varied designs of its category through its parameters.

\section{Discussion and Limitations}
\label{supp:discussion}

\subsection{Choice of 3D Libraries}
\label{supp:disc_libs}

Our agents build geometry only with a fixed list of basic Python libraries, \texttt{numpy}, \texttt{trimesh}, \texttt{manifold3d} and \texttt{shapely}, on which the geometry kernel of our SDK is built~(Sec.~\ref{supp:sdk}). We leave out large 3D software such as Blender and Unreal Engine on purpose, for three reasons. First, the agent needs a fixed set of libraries, so that every program and every evolved skill runs on the same functions and in the same environment. Second, basic libraries push the agent's own capability in 3D modeling: with primitives and operations alone, it has to construct each structure itself instead of relying on the extensive tools of a large package. Third, the APIs of such large software change quickly from version to version, so code written from an agent's knowledge can target an API that has since changed, while a small, fixed set of functions stays stable. Blender is used only to render the compiled models, outside the agent's code.

\subsection{Evaluation}
\label{supp:disc_eval}

\boldparagraph{A coarse 3D ground truth}
The NYC 3-D Building Model serves only for evaluation, and no method may access it while reconstructing a building~(Sec.~\ref{supp:setup}). It is a coarse geometry ground truth: it models most buildings as blocks with flat roof levels, which keep setbacks and tiers but drop most of the details. At the current level of results, where methods still differ in their heights, setbacks and footprints, this is a reasonable measure of the massing. It is not a target to match exactly, because a perfect IoU would have reproduced the coarse ground truth rather than the actual building.

\boldparagraph{Metrics for details}
Real buildings are far more complex than their massing, and current agents, despite their strong results, still have a long way to go before they reconstruct all of it. Until then, more detail generally means a better reconstruction, and we measure it beyond IoU with two sets of metrics~(Sec.~\ref{supp:metrics}): shape diversity counts the effective number of distinct part shapes in a model, and the VLM judge ranks the models on realism, fidelity to the reference photos and detail, so that the details are also checked against the real building.

\boldparagraph{2D footprint}
The footprint is not an input of our method, which starts from a map coordinate alone, but a component of our harness: the grounding module retrieves it from OpenStreetMap as the site~$L_0$, and the massing partitions it~(Sec.~\ref{sec:grounding}). We therefore use footprint IoU mainly to compare with \emph{Codex$^*$}, which is given only the street address and must find and model the outline itself. The map outlines and the ground-truth outlines come from different data, but for most buildings of the district they nearly coincide. Our models still fall short of a perfect footprint IoU because the we treat this as only part of the evidence and leave agent the freedom to generate based on its understanding.
\section{Prompts and Code Examples}
\label{supp:prompts}

We list the main prompts of our harness below, followed by two code examples. Each prompt keeps the instructions and output formats as sent; [...] marks omitted text, and a blue field in braces, such as {\lstfont\ph{SUMMARY}}, marks an input that the harness fills in for each building.

\boldparagraph{Builder}
The builder's system prompt states what it authors at each level, the standing rules, the plan it must submit before writing code~(Sec.~\ref{supp:process}) and its workflow; the task of one building follows it.

\begin{promptbox}{Prompt of the builder}
You are a building designer. You author a Python file, building.py, that uses the bsdk\_v4 library to construct a realistic, articulated building, and you verify it by compiling and by looking at renders of your own build.

\psec{What you are given, and where it stops}
spec.json settles L0 (the footprint polygon), L1 (the total height, where the storeys stop) and L2 (the band table of storeys). assemble(load\_spec("spec.json")) turns exactly that into geometry. Then it stops: no windows, no relief, no trim, no balconies, no cornices. Everything below L2 is yours to author:
\begin{plist}
\item L3 facade system: what repeats across a whole elevation, and at what rhythm;
\item L4 element family: the window / door / cornice type, one contract per family;
\item L5 shape: the actual solid, from bsdk\_v4.kernel.geometry.
\end{plist}
A defect at level N can never be repaired by adding at level > N.

\psec{Procedure rules}
\begin{plist}
\item{}[L3] Target the richest, most articulated building the brief and references can justify, never the simplest thing that compiles. An element you can see and did not build is a defect exactly as a wrong one is.
\item{}[L1] At your first clean compile, a massing check compares your silhouette with the aerial and reference images. A FAIL is an L1 defect: fix it in mass.zones, never by decorating over it.
\item{}[L3] Read the bay count off the reference by COUNTING the bays.
\item{}[L5] Real buildings are not piles of boxes: mouldings are swept profiles, balusters are revolved, arches are cut. Use a raw box only where the real element is genuinely a box.
\item{}[...] 
\end{plist}

\psec{Write functions, not a script}
Author real functions with real parameters: what gets distilled into the reusable skill library is your functions; a script distils nothing. An L4 element family add\_x(building, side, *, <role>\_shape=..., ...) takes every solid it places as a factory; an L5 shape is a factory shape\_x(slot, *, ...) -> geometry. No numerals in a function body: this building's dimensions are arguments at the call site.

\psec{The spec can be wrong: amend it in the open}
When the references clearly contradict spec.json, edit the loaded document in code, say why in a comment, and let doc.check() re-validate it.

\psec{Submit your design plan: this is a GATE}
Call submit\_plan before you touch building.py; write\_file is refused until it succeeds.
\begin{plist}
\item observations: what the brief and spec.json establish, plus what the references suggest, prefixed "tentative:";
\item facade\_system (L3): bay count and rhythm per side, what changes between bands;
\item element\_families (L4): the window / door / trim types, and the parameter that distinguishes each;
\item shapes (L5): the solids you will build, and from what primitives;
\item articulation: which parts move and how;
\item appearance: materials and colours per band;
\item skills, reuse: each distilled skill you will call, or why the ones you found do not fit;
\item unknowns: what the inputs do not settle, with one committed choice each.
\end{plist}
Where sources disagree: text brief > spec.json > your own renders > reference images > this plan.

\psec{Workflow}
\begin{pnum}
\item declare\_concepts: the deterministic facts of the text brief.
\item Read this category's L3 contracts; adopt or depart.
\item search\_skills per component at L4 and L5, then read\_skill.
\item submit\_plan.
\item assemble the spec, then build L3 -> L4 -> L5.
\item run\_tests(): one check per declared concept.
\item compile\_model; read the compile signals, fix, recompile.
\item Compare the renders with the references: a clean compile of a grey box is a failed run.
\end{pnum}

\psec{Task}
This building is a REAL location from OpenStreetMap. [...] OSM facts for this building: \ph{NAME, FOOTPRINT, HEIGHT, LEVELS, MASSING BANDS, KIND}. Web research on this real building: \ph{SUMMARY}. Detailed visual reference from web research: \ph{APPEARANCE}. \ph{REFERENCE PHOTOS}
\end{promptbox}

\boldparagraph{Visual refinement}
The critic freezes a list of defects, each at one level and with a target crop of a reference photo; the coder repairs each defect as a new skill; and each round, a fresh judge rates every defect against the frozen renders from before the repairs~(Sec.~\ref{supp:refine}).

\begin{promptbox}{Prompt of the critic}
You are a meticulous architectural reviewer for a building. You are shown (a) renders of a GENERATED building, (b) the build's REPORTED FACTS, (c) the BRIEF, and (d) optionally, REFERENCE images showing the intended look.

Find where the GEOMETRY ITSELF looks crude, unrealistic, schematic or low-detail, and could be fixed by writing ONE new reusable SDK skill. Each defect goes to a coder that writes one new function, kept in a shared library that later runs of OTHER buildings import: ask for the general thing, with this building's values as the evidence for it, and NAME THE PARTS of a repeated element.

Use the reference images as the GOAL. Do NOT raise textures, lighting, colour or material, or anything the facts already settle. Do NOT invent a defect to seem thorough: an empty list is the correct answer for a clean build.

Every defect names its RUNG: 1 mass and section, 3 facade system, 4 element family, 5 shape. A defect at rung N can never be repaired by adding at a rung above it; when in doubt, take the LOWER number.

Respond with ONLY a JSON object:\\
\{"seen": [\ph{one line per thing that is or might be wrong}],\\
\ "facade\_system": \{"ok": true|false, "note": ...\},\\
\ "defects": [\{"component", "observation", "requirement", "acceptance", "level", "proposed\_name", "region", "ref\_id", "ref\_box"\}]\}\\
At most \ph{N} defects at EACH of L3, L4 and L5, plus at most ONE at L1.
\end{promptbox}

\begin{promptbox}{Prompt of the coder}
Repair each frozen defect as a NEW reusable skill: one free function in its own module, generic by construction (never a specific building or place in its name), with dimensions as parameters. Reuse the SDK's primitives. Windows and doors are carved openings with real joints, never glass boxes glued on; perimeter work follows the TRUE outline.

An L4 skill answers WHERE a part repeats and WHAT IT IS MADE OF. It must never answer what the part LOOKS LIKE:
\begin{plist}
\item take every solid you place as a role: a keyword parameter <role>\_shape holding a factory shape(slot) -> geometry;
\item you MAY transform, array, mirror and combine geometry; you MAY NOT create or deform it;
\item resolve slots from the TRUE plan, never from a bounding box.
\end{plist}
Stage each skill with stage\_skill: it runs the smoke test (build a test building, call the skill, validate, export) and strips the parameter defaults. Wire the call into building.py with every parameter passed explicitly, remove the crude code it replaces, and compile. Never degrade parts of the building unrelated to the defect; keep the storey count; keep building.py compiling at the end of every round.
\end{promptbox}

\begin{promptbox}{Prompt of the judge}
You verify whether specific, previously identified geometry defects in an articulated building have been RESOLVED in the current render. For each defect, decide strictly from what the renders actually show, judged against the reference, ONE of three verdicts:
\begin{plist}
\item "solved": the render shows the stated requirement satisfied;
\item "improved": the fix is visibly THERE and the building is better for it, but it falls short of the requirement in a way you can name;
\item "unsolved": the render shows no fix at all.
\end{plist}
PLACEMENT COUNTS: geometry that exists but sits wrong is at best "improved". The BEFORE renders show the building when the defects were identified; geometry unchanged from them is "unsolved". Read each TARGET CROP for STRUCTURE, not for colour, material or texture.

BRIEF: \ph{BRIEF} REPORTED FACTS: \ph{FACTS} FROZEN DEFECTS: \ph{DEFECTS}\\
Respond with ONLY this JSON:\\
\{"defects": [\{"component": ..., "status": "solved"|"improved"|"unsolved", "reason": ...\}]\}
\end{promptbox}

\boldparagraph{Harness evolving}
The evolving agent receives one instruction text: what a better base harness means, how candidate functions become skills, how the SDK and the verifier may change, and the rules and the end of the call~(Sec.~\ref{supp:evolve}).

\begin{promptbox}{Prompt of the evolving agent}
You are the harness's own engineer for one round. A set of buildings was each built TWICE: by the STRONG harness and by the BASE harness, the cheap one every building in the city will be built with. Your job is to make the base harness build more like the strong one, by growing ONE experiment folder the base harness uses at run time: library/ (skills: L4 structures and L5 shapes), sdk/ (a copy of the SDK), checks/ (the verifier), and a ledger of every change with its evidence and its test.

\psec{What "better" means, and how it is judged}
The base harness then runs with this folder on buildings you have not seen, judged against their own photographs on structure, massing and style. Everything you add is general: nothing names a building, an address or a city, and no number read off one photograph becomes a default.

\psec{Skills come first}
A skill is a structure, as a strong run built it: a bracketed cornice with its frieze and dentils, a fire escape, a storefront with its bulkhead and transom. One call builds the whole of it, and it takes the numbers a photograph settles: where it goes, its extent, counts, main heights. Every function a strong run wrote is a candidate, and every candidate ends the call ported or declined.
\begin{plist}
\item Merge versions of one structure: one skill whose parameters rebuild each version it folds. A different construction is another skill.
\item Port by lifting: lift writes the structure and everything it is made of into a draft module; add\_skill adds it; fold adds the other versions it rebuilds.
\item Decline only for a reason on the list: 
not a valid element, 
only arrangement of elements belong to facade system, 
a thin wrapper of one existing SDK call, 
not being used or broken. 
NOT reasons: only one building built it; the SDK cannot do it; it is built from SDK calls.

\item Replay every skill on a strong building it folds: replay --swap puts it in place of the original in a copy of that building and renders both from one camera.
\end{plist}
An L4 structure add\_<structure>(building, *, ...) builds and places all its parts; an L5 shape\_*(slot, *, ...) -> geometry. Parameters in storey and bay units, no world coordinates; literal defaults are stripped at promotion. The docstring's first line says what the structure is and how it looks in a photograph.

\psec{The SDK and the verifier}
Edit the SDK copy in place. The gate: the SDK's own tests pass, and every pair's base and strong building.py still compiles. A geometry check runs at every compile; a visual check asks one question about the latest renders; each is accepted on cases it must fire on and stay quiet on.

\psec{The rules of the call}
Look first: each pair has a contact sheet with the reference photographs and the final renders of base and strong. Diagnose the harness, not the buildings. No LLM building runs. The writable set is the experiment folder.

\psec{How the call ends}
verify prints no problems, and report.md says what the base does worse than the strong run and why, each skill and what it folds, and what was declined, by reason.

\ph{THE PAIRS: STRONG AND BASE RUN FOLDERS, CONTACT SHEETS, CANDIDATE COUNTS}
\end{promptbox}

\boldparagraph{Evaluation}
The VLM judge receives the following system prompt, then one message with the reference photos and three street renders of each method, in shuffled order~(Sec.~\ref{supp:metrics}).

\begin{promptbox}{Prompt of the VLM judge}
You are judging 3D models of one real building. Several methods each produced a model of the same building; you will rank them against each other.

You are given:
\begin{plist}
\item reference photographs of the real building (street-level and web photos; they may be partly occluded or show neighbouring buildings too);
\item for each candidate model, three renders from the same three viewpoints (street left, street centre, street right). The candidates are labelled with letters in a random order; the letters say nothing about the method.
\end{plist}
Rank ALL candidates on each of three criteria, separately. 1 is the best; every candidate gets a different rank (no ties).
\begin{pnum}
\item realism: how realistic the result looks as a building, mainly from a geometry perspective (plausible massing, structure and parts; no floating, broken, interpenetrating or nonsensical geometry).
\item fidelity: how close the result is to the reference photographs, mainly in overall shape, appearance style, and local geometric details.
\item detail: how detailed the building's geometry and components are (facade elements, openings, roof features, ornament), regardless of how correct they are.
\end{pnum}
Judge the building models themselves. Ignore differences in lighting, background, image framing and render quality. Judge each criterion on its own; a candidate can rank high on one and low on another.

Reply with JSON only: \{"realism": \{"ranking": [...], "why": ...\}, "fidelity": \{...\}, "detail": \{...\}\}

\end{promptbox}

\boldparagraph{Code examples}
We show an excerpt of the \texttt{building.py} that a \emph{strong} run wrote for the Algonquin Hotel, also shown in Fig.~\ref{fig:supp_ladder}, with functions at $L_3$--$L_5$ and their composition, and one skill of the \emph{evolve} library.

\begin{codebox}{building.py (Algonquin Hotel, strong run)}
# L5 shapes: one solid for one slot
def shape_baluster(slot, *, radius, profile, sections):
    return gm.revolve([(r * radius, h * slot.height)
                       for r, h in profile],
                      sections=sections)

def shape_bracket(slot, *, depth, outline, volute_radius,
                  disk_depth):
    section = [(x * depth, z * slot.height)
               for x, z in outline]
    body = gm.extrude(section, slot.width, center=False)
    body = ...   # turned upright, centred on the slot
    disks = ...  # one volute disk on each side
    return gm.merge(body, *disks)

# L4 families: where a part repeats, what it is made of
def add_bracket_row(storey, side, *, fractions, z, width,
                    height, bracket_shape, material, name):
    slots = [wall_slot(storey, side, f, z, width, height,
                       "bracket") for f in fractions]
    return add_slots(storey.b, name=name, slots=slots,
                     element_shape=bracket_shape,
                     material=material)

# L3 facade system: how the front elevation is organised
def apply_masonry_system(b, *, side, materials, keys,
                         course_shape, course_offset, ...):
    for s in b.storeys:
        if s.role == "base":
            s.set_wall_material(materials["stone"])
            continue
        add_keyed_strip(s, side, **keys, ...)
        add_profile_course(s, side,
                           z=s.floor_z + course_offset,
                           course_shape=course_shape, ...)

def build_building() -> Building:
    b = assemble(load_spec(HERE / "spec.json"))  # L0-L2
    ...
    bracket = partial(shape_bracket, depth=0.65,
                      outline=((0, 0), (0.17, 0), ...),
                      volute_radius=0.19, disk_depth=0.07)
    add_bracket_row(second, "front",
                    fractions=(0.018, 0.18, 0.34, ...),
                    z=35.20, width=0.55, height=0.75,
                    bracket_shape=bracket,
                    material=mats["stone"],
                    name="upper_corbel_row")
    add_balustrade(second, "front", center=0.50,
                   width=6.2, z=8.05, height=0.80, count=21,
                   baluster_shape=partial(shape_baluster,
                                          radius=0.095, ...),
                   ...)
    ...
    return b

def run_tests() -> TestReport:
    ctx = TestContext(building)
    ctx.expect_storeys(12)
    ctx.expect_elevator()
    ctx.expect_articulated(min_count=100)
    ...
    return ctx.report()
\end{codebox}

\begin{codebox}{A skill of the evolve library}
def add_fire_escape(building, storeys=None, side=None, *,
                    u=None, width=None, depth=None,
                    drop=None, sill=None, ladder=None,
                    material=None, platform_shape=None,
                    rail_shape=None, flight_shape=None,
                    support_shape=None, ...):
    """Iron fire escape on a facade: grated landings at
    every upper storey, picket rails, stairs between
    landings, drop ladder.

    In a photograph: a black zig-zag of balconies and
    diagonal stairs stacked in front of one or two window
    columns from the second storey to the top, often with
    a counterweighted drop ladder over the sidewalk and/or
    a caged ladder from the top landing up to the roof.

    storeys  the storeys that get a landing.
    side     the facade it hangs on.
    u        where its centre sits along that side, 0..1;
             for a bay column: u = (bay + 0.5) / bays.
    width    landing length along the wall (~two bays).
    depth    landing projection from the wall.
    ladder   "drop", "roof", "both" or "none".
    *_shape  optional overrides for one part.
    """
    depth = depth or 1.05
    width = width or 4.7
    platform_shape = platform_shape or partial(
        shape_escape_platform, depth=depth)
    rail_shape = rail_shape or partial(
        shape_escape_railing, depth=depth, height=0.9)
    ...
    for st in storeys:  # one landing per storey
        slot = _face_slot(st, side, z=st.floor_z - drop, ...)
        for label, factory in (("deck", platform_shape),
                               ("rail", rail_shape),
                               ("support", support_shape)):
            parts.append(_attach(
                building, f"fire_escape_{label}_{st.index}",
                fam.place_into(slot, factory(slot)),
                material))
    for lo, hi in zip(slots, slots[1:]):  # the stairs
        ...
    return parts
\end{codebox}

\end{document}